\documentclass[11pt]{article}
\usepackage{wedex}
\newcommand{\reporttitle}{WEDex: Can Frontier Models Control\texorpdfstring{\\}{ }Two Dexterous Hands in the Real World?}
\title{\reporttitle}
\author{\hyperlink{contributions}{WorldEngine Team$^{\ast}$}}
\reportnote{Core contributors and the roles of the team are listed in \hyperlink{contributions}{Contributions and Acknowledgments} on page~\pageref{sec:contributions}.}
\date{December 2026}
\newcommand{\coderepo}{\href{https://github.com/worldEngineDev/WEDex-Harness}{github.com/worldEngineDev/WEDex-Harness}}
\reportlinks{\reportlink{\faGlobe}{Blog}{\href{https://worldengine.ai/wedex/}{worldengine.ai/wedex}}\hspace{1.8em}\reportlink{\faGithub}{Code}{\coderepo}}
\hypersetup{pdftitle={\reporttitle},pdfauthor={WorldEngine Team},
  pdfsubject={Real-world evaluation of frontier models as robot agents},
  pdfkeywords={WEDex, robot evaluation, dexterous manipulation, bimanual manipulation, LLM agents}}
\begin{document}
\maketitle
\begin{abstract}
We present WEDex, a real-world benchmark in which frontier models control a bimanual robot with two five-fingered hands. Every model uses the same harness: at each decision it sees three camera images and a text state report and answers with tool calls that locate points, move the arms and shape the hands. We evaluate seven models, each at its provider's high reasoning setting, on 33 tasks in 4,305 trials, and a human judge scores every trial against a rubric of steps. With the full harness the best model, GPT-6.3 Astra, succeeds in 45.2\% of its trials and the weakest in 4.8\%. Success does not hold up across repeated trials: the best model solves 22 tasks at least once but only 5 in all ten. Over 40\% of full-harness trials complete no rubric step, and those that get further most often stall where a held object has to act on another, such as a key entering a lock. When models declare a task done, Claude Opus 5.5 is wrong in 14 of 33 cases, Gemini 4 Neon and GPT-6.3 Astra in only 3\% and 5\%. On 19 core tasks, removing depth perception does not lower success; removing calibration as well lowers it by 10.8 percentage points, and removing the library of hand postures lowers it by 6.8 points on average, though not for the best model. Three of the models also ran at lower and higher reasoning settings, in 1,045 more trials: at their highest settings two of them spend most of their trial time waiting for replies and succeed less often. Task cards, trial videos and the data behind each chart are on the \href{https://worldengine.ai/wedex/}{project blog}, and the harness code is available at \coderepo.

\end{abstract}
\vfill{\setlength{\intextsep}{0pt}\begin{figure}[h!]
\centering
\newcommand{\ff}{\fontsize{6.5}{7.7}\selectfont\sffamily\hyphenpenalty=10000\exhyphenpenalty=10000}%
\newcommand{\fc}{\fontsize{5.3}{6.5}\selectfont\ttfamily}%
\begin{tikzpicture}[x=1mm,y=1mm,
  every node/.style={inner sep=0,outer sep=0,font=\ff,text=ink},
  box/.style={draw=rule,line width=.4pt,fill=paper,rounded corners=1.2mm,inner xsep=1.4mm,inner ysep=1.4mm,align=left,anchor=north west},
  hdr/.style={fill=tabbar,text=white,font=\fontsize{5.8}{6.4}\selectfont\sffamily,minimum height=2.8mm,anchor=south west,inner xsep=.9mm,text depth=0pt},
  flow/.style={-{Stealth[length=1.5mm,width=1.2mm]},line width=.65pt,draw=ink2,rounded corners=1.2mm}]
\node[anchor=base west,font=\sffamily\small\bfseries] at (0,57.4) {a};
\node[anchor=base west,font=\sffamily\footnotesize\bfseries] at (3.7,57.4) {The robot and the decision loop};
\node[anchor=base west,font=\sffamily\small\bfseries] at (103,57.4) {b};
\node[anchor=base west,font=\sffamily\footnotesize\bfseries] at (106.7,57.4) {Results with the full harness};
\node[anchor=south west] (robot) at (0,20.5) {\includegraphics[width=33mm]{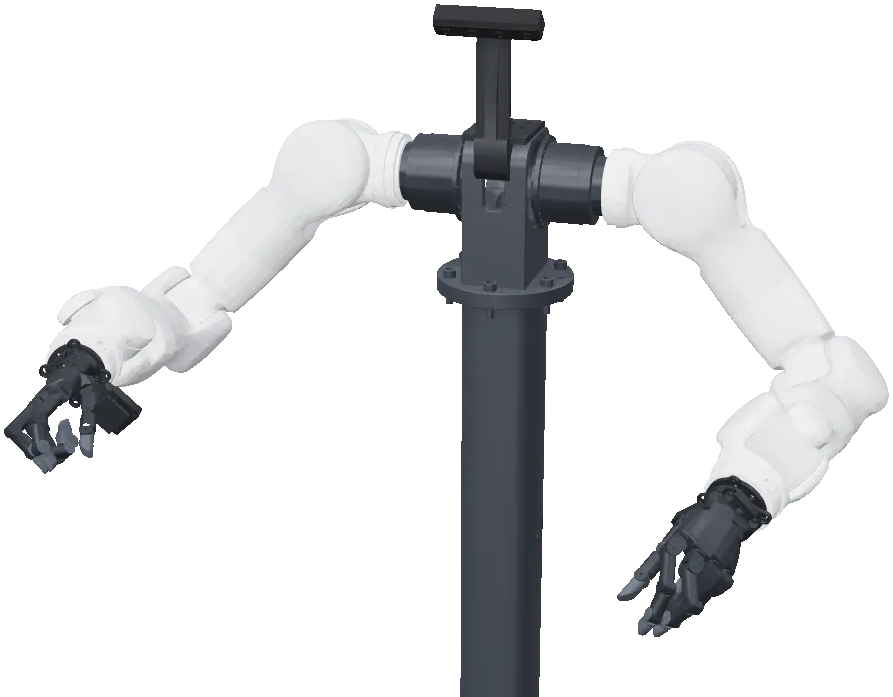}};
\node[anchor=north west,align=left,text width=33mm] at (0,18.6) {{\bfseries Robot}\\[.5mm]
  \color{ink2}two 7-joint arms with five-fingered hands of 20 joints each; a head camera with depth and a camera on each wrist};
\def\obsh{12.6}
\node[anchor=north west] (ego) at (38.4,52.4) {\includegraphics[height=\obsh mm]{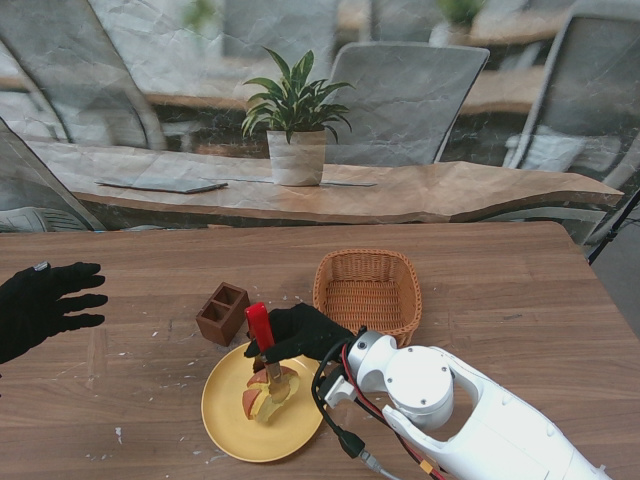}};
\node[anchor=north west] (wl) at ($(ego.north east)+(.7,0)$) {\includegraphics[height=\obsh mm]{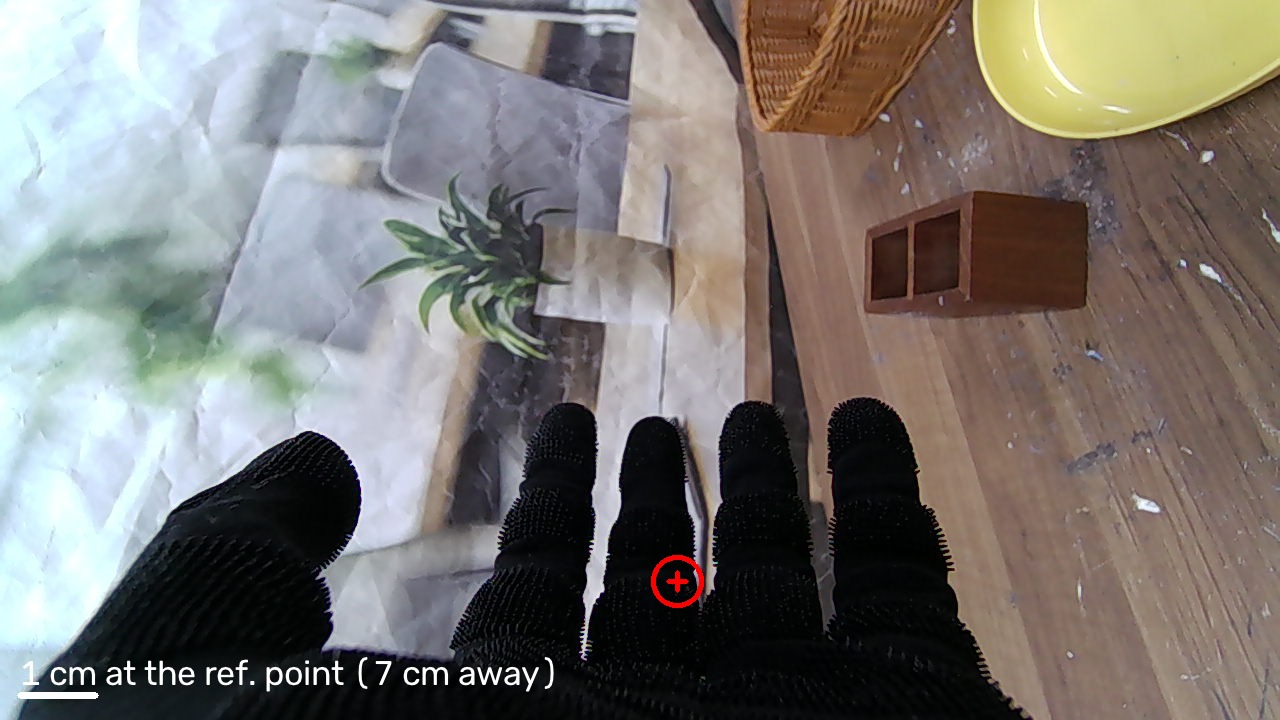}};
\node[anchor=north west] (wr) at ($(wl.north east)+(.7,0)$) {\includegraphics[height=\obsh mm]{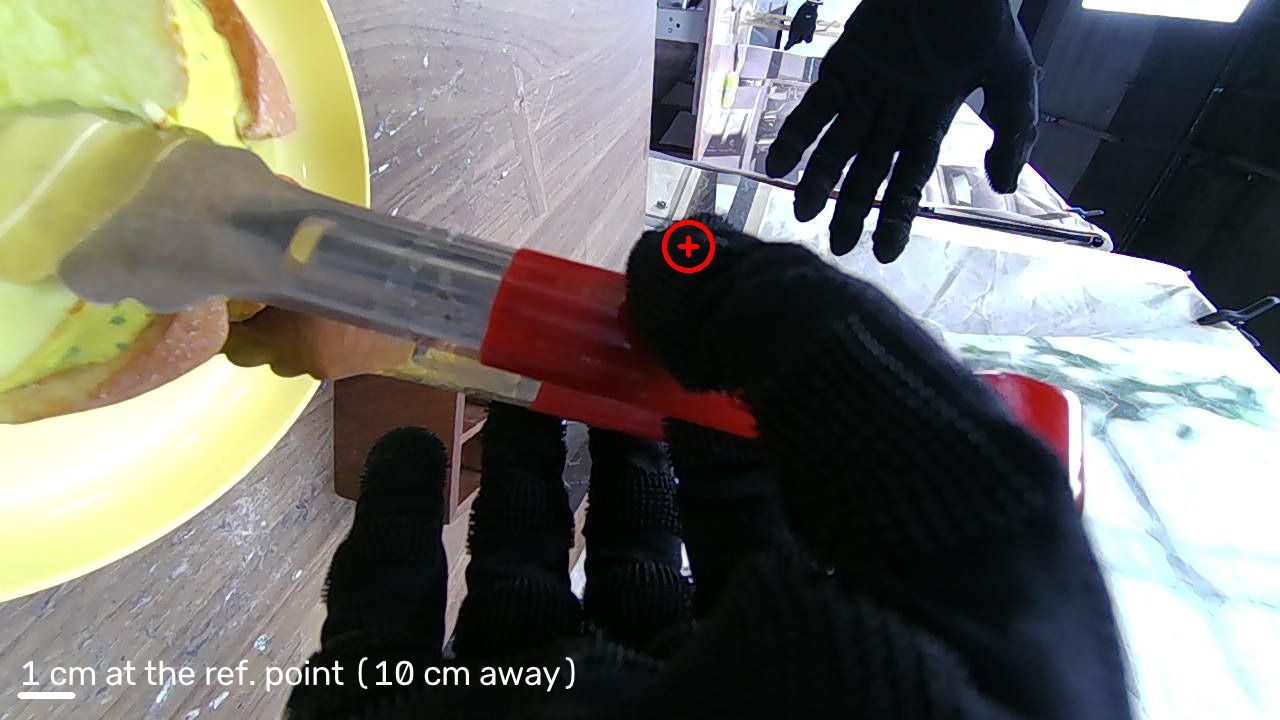}};
\path let \p1=($(ego.east)-(ego.west)$), \p2=($(wl.east)-(wl.west)$) in
  node[hdr,minimum width=\x1,text width=\x1-1.8mm] at (ego.north west) {Head camera}
  node[hdr,minimum width=\x2,text width=\x2-1.8mm] at (wl.north west) {Left wrist camera}
  node[hdr,minimum width=\x2,text width=\x2-1.8mm] at (wr.north west) {Right wrist camera};
\node[anchor=north west,align=left] at (38.4,38.6) {{\bfseries Observation}\enspace\color{ink2}three images and a text state report\\[.6mm]
  {\fc\color{ink}Decision 59; 28.6 of 40 minutes used. [...]}};
\node[box] (harness) at (38.4,31.4) {\parbox[t][25.4mm][t]{24.6mm}{\raggedright{\bfseries Harness}\\[.5mm]
  \color{ink2}checks each motion against the robot's CAD model and limits, runs it and reports what it measured\\[1mm]
  {\fc\color{ink}arrived; error 0.5 mm;\\lowest fingertip 10.5 cm\\over the table}}};
\node[box] (model) at (68.4,31.4) {\parbox[t][25.4mm][t]{28.2mm}{\raggedright{\bfseries Model}\enspace\color{ink2}replies with 1--6 tool calls, at most one of them a motion\\[1mm]
  {\fc\color{ink}move\_palm(hand="right",\\
  \ reference="palm\_centre",\\
  \ to=[0.398, 0.005, 0.787],\\
  \ stop\_on\_contact=true)}}};
\draw[flow] (22,44.8) -- (22,46.6) -- (37.6,46.6);
\draw[flow] (93,36.2) -- (93,32.2);
\draw[flow] (harness.east -| model.west) ++(-.2,0) -- ($(harness.east)+(.4,0)$);
\draw[flow] (37.9,25.5) -- (33.6,25.5);
\node[anchor=south west] at (103,0) {\includegraphics{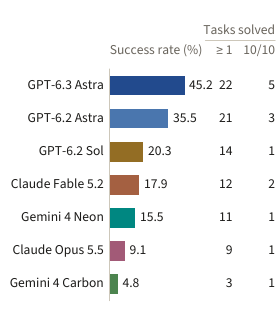}};
\end{tikzpicture}
\caption{\textbf{WEDex.} (a)~At each decision the model receives three camera images and a text state report and replies with tool calls; the harness checks each motion against the robot's model and limits, carries it out and reports what was measured. The images, reply and report are from decision 59 of the only successful trial of serving bread with tongs, as the right hand lowers the bread toward the plate. (b)~Success rate per model over 33 tasks with 10 trials each, and the number of tasks solved at least once and in all ten.}\label{fig:overview}
\end{figure}
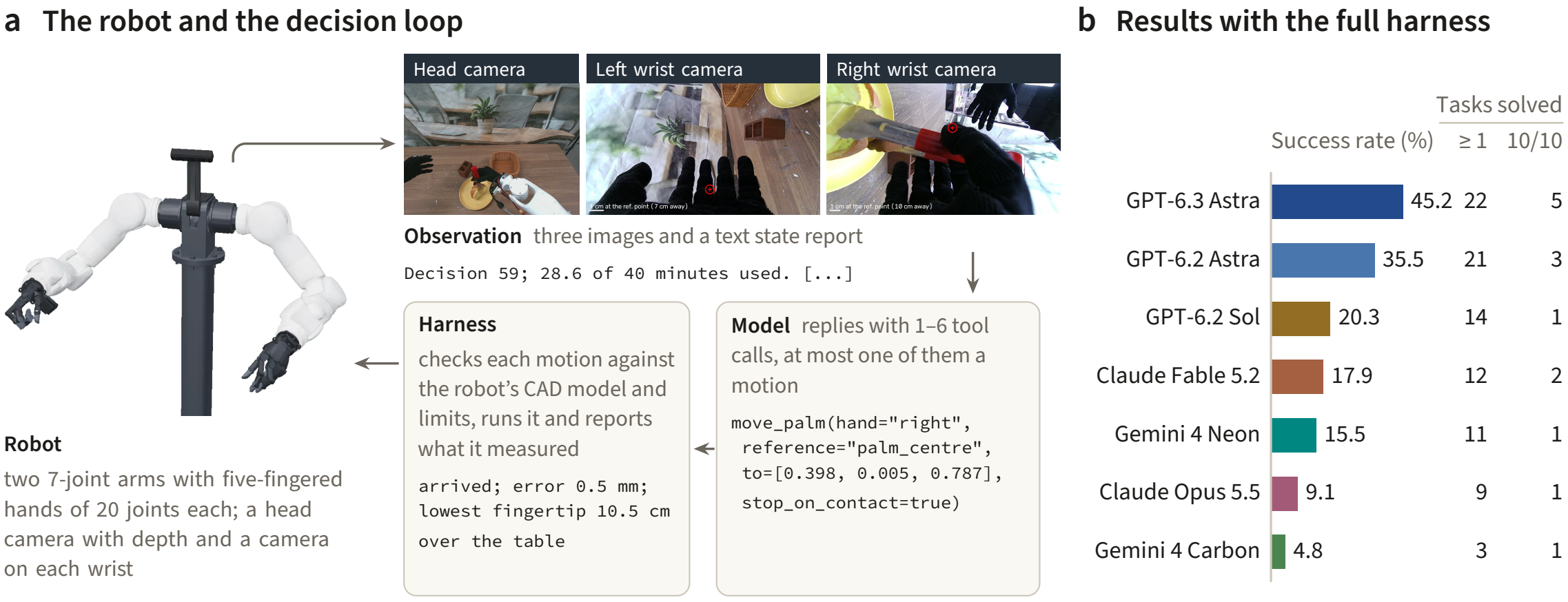
}\vfill
\clearpage
\section{Introduction}\label{sec:intro}

Consider the padlock task. The robot has to take a key out of its box, insert it into the padlock, turn it to open the lock, and put the padlock on the table with the key in it. Seven frontier models attempted the task ten times each. In 50 of the 70 trials the key left the box. None of the 50 got past the next step, where the key has to be aligned with the keyhole and pushed in.

Frontier language models now read images, call tools and carry out long sequences of actions. This report asks whether that ability extends to a robot with two five-fingered hands that the model controls only through a tool interface, with no training on the robot. A hand with 20 joints has a far larger action space than a parallel-jaw gripper, and the tasks that need it, such as turning a key, cutting paper with scissors or dealing cards from a stack held in one hand, involve contact that the model can observe only through images and a few measurements.

Language models have long been used to plan and program robot behavior, and recent studies wrap a frontier model in a harness of perception and motion tools and use it as a zero-shot policy (\cref{sec:related}). Most evaluations of such agents are in simulation or use parallel-jaw grippers \citep[e.g.,][]{yang2025embodiedbench,xdof2026ember,artificialanalysis2026aarobotics}, and the few with five-fingered hands cover a handful of tasks \citep{currentrobotics2026tabletop,sensenova2026has}.

We built WEDex to measure how far a frontier model can get with two such hands. The robot has two seven-joint arms with five-fingered hands, a head camera with depth and a camera on each wrist (\cref{fig:overview}a), and every model drives it through the same harness. At each decision the model gets three camera images and a state report and answers with one to six tool calls, at most one of which moves the robot. The harness checks the command, carries it out and sends back new images and a report. A trial ends when the model declares the task done or gives up, or when its 40 minutes run out. Each model is queried through its provider's API at the high reasoning setting.

The benchmark has 33 tasks, from putting three balls into a bin to tying a knot. Each model attempts each task 10 times, and a human judge scores every trial against a rubric of steps. On 19 core tasks we also run three ablations, with five trials per model and task: without the library of named hand postures, without depth perception, and without depth perception or camera calibration. The model comparison and the ablations come to 4,305 judged trials. A separate experiment runs three of the models on the core tasks at lower and higher reasoning settings, in 1,045 more trials. The best model, GPT-6.3 Astra, succeeds in 149 of its 330 trials (45.2\%); the weakest manages 4.8\% (\cref{fig:overview}b).

This report makes four contributions.
\begin{enumerate}
\item \textbf{A real-robot benchmark.} It has 33 tasks in seven categories for a bimanual robot with two five-fingered hands, a rubric of steps for every task, 10 trials per model and task, and a human judge for every trial.
\item \textbf{A shared harness and three ablations.} All models use the same harness with 15 tools. Each ablation deletes a group of capabilities from the tools and the prompt alike, so a model is never offered something it cannot use.
\item \textbf{Findings on seven models.} Success is inconsistent across repeated trials. Many trials fail at the first grasp, and those that get further most often stall where a held object has to act on another, like a key in a lock. On the 19 core tasks, removing depth perception does not lower success but removing calibration as well does, and the posture library helps on average but not the best model. Models also differ in how they end a trial and in how often they are right when they say a task is done. In 1,045 more trials at other reasoning settings, higher settings do not reliably raise success: at their highest settings two of three models spend most of their trial time waiting for replies and succeed less often.
\item \textbf{Public release.} The project blog has the leaderboard, a card for each task with its instruction and rubric, trial videos and the data behind each chart. The harness code is available at \coderepo.
\end{enumerate}

\section{Related work}\label{sec:related}

\paragraph{Language models as robot planners and controllers.} Early systems used a language model to choose among skills the robot already had, scoring them with learned affordances \citep{ahn2022saycan} and closing the loop with text feedback \citep{huang2022inner}. Later ones let the model write programs that call perception and control functions \citep{liang2023code,singh2023progprompt}, or produce constraints, keypoints and value maps that a planner turns into motion \citep{huang2023voxposer,huang2024rekep}. Others let the model act by choosing among candidate points marked on the image \citep{nasiriany2024pivot,liu2024moka}; our \tool{locate} tool similarly turns a pixel chosen by the model into a 3D target. Recent work runs frontier models as zero-shot policies inside harnesses of perception and motion tools, mostly with grippers or in simulation \citep{zhang2026unexpected,fu2026capx,li2026roboharness,wang2026justrua,ye2026reins}. Some of these studies ask what the harness contributes. In simulation, performance falls as human-crafted abstractions are removed \citep{fu2026capx}; a harness of perception tools, including calibrated depth, raises a frontier model's success on LIBERO-PRO \citep{li2026roboharness}; and scene geometry helps most among the design choices a controlled study tested \citep{wang2026justrua}. Anthropic's study of Claude models controlling robots finds that the abstraction level of the interface strongly affects what a model can do \citep{berman2026claude}. WEDex removes capabilities from the harness on a real robot with two five-fingered hands.

\paragraph{Vision-language-action policies.} Vision-language-action models fine-tune a pretrained vision-language model on robot trajectories so that it outputs actions \citep{brohan2023rt2,kim2024openvla}. Generalist policies are trained on pooled data from many robots \citep{oxe2023open}, and flow-matching designs reach dexterous, long-horizon behavior \citep{black2024pi0,physicalintelligence2025pi05}. Humanoid foundation models learn first from egocentric human video and then from robot data, either with a vision-language backbone and a flow-based action expert trained in stages \citep{wei2026psi0} or with a world-action model pretrained on latent actions \citep{heng2026wedream}. Gemini Robotics builds such a policy on a frontier vision-language model and also reports zero-shot control by its embodied-reasoning model through generated code \citep{geminiroboticsteam2025gemini}; in Gemini Robotics 1.5, the embodied-reasoning model directs the policy \citep{geminiroboticsteam2025gemini15}. These policies are trained on robot data. The models in this report are general-purpose and control the robot only through tool calls, and the harness contains no trained manipulation policy. A frontier model can also direct a trained policy \citep{yao2026profiling}; in WEDex it controls the robot directly.

\paragraph{Benchmarks and evaluation methodology.} Most benchmarks of foundation models on embodied tasks are in simulation or ask questions about images \citep[e.g.,][]{yang2025embodiedbench}, and recent reports on frontier models mostly use simulators \citep[e.g.,][]{huang2026frontier,yang2026robotworld}. For trained policies, RoboDojo combines simulated and real tasks with a public leaderboard \citep{chen2026robodojo}. Real-robot evaluations of frontier models are rarer: Ember-0 with 16 bimanual tasks \citep{xdof2026ember}, AA-Robotics with eight tasks on one arm \citep{artificialanalysis2026aarobotics}, a Robocurve report with two tasks \citep{robocurve2026gpt6}, Reins with five \citep{ye2026reins}, and two works with Wuji hands, CurrentDojo \citep{currentrobotics2026tabletop} and a technical report on one model \citep{sensenova2026has}. For real-world evaluation in general, best-practice guidelines call for reporting the number of runs, initial conditions, success criteria and failure descriptions \citep{kressgazit2024robot}; other work offers sequential tests for comparing policies with few trials \citep{snyder2025your} and blind pairwise comparisons across many sites \citep{atreya2025roboarena,nguyen2026robocolosseum}. We repeat trials, use a human judge, and report \passat{$k$} and \passhat{$k$}, which come from code generation \citep{chen2021evaluating} and tool-agent evaluation \citep{yao2024taubench}. Because an agent also reports when it thinks a task is done, some studies measure how often that report is wrong. Ember-0 reports that a done call is correct 57\% of the time on average, from 38.2\% to 78.8\% across models \citep{xdof2026ember}, and other work finds agents that explain away anomalies or take unfinished tasks for finished ones \citep{xie2026leaf,yang2026robotworld}.

\paragraph{Dexterous and bimanual manipulation.} Learned bimanual systems rely on teleoperated demonstrations \citep{zhao2023learning,lin2024learning}, and reinforcement learning in simulation has produced in-hand reorientation on real hands \citep{openai2020learning,chen2023visual}. Bi-DexHands is a simulated benchmark for two hands \citep{chen2022towards}. Human grasp taxonomies \citep{cutkosky1989grasp,feix2016grasp} classify grasp types, and one recent system uses taxonomy-level grasp commands as the interface to a learned finger policy \citep{park2026grit}; the named postures of our library play a similar role. Systems that put a vision-language model in charge of a dexterous hand usually pair it with a learned low-level controller \citep{zhong2025dexgraspvla} or a small set of primitives \citep{kim2026zerodex}. Direct control of the fingers by a frontier model is harder: in Galbot's evaluation, GPT-6 Astra struggled to coordinate finger contacts in direct in-hand control, and on ten simulated dexterous tasks it scored 16.6 of 100 when controlling the hand directly and 61.6 when correcting the actions of a trained policy \citep{galbot2026systematically}.

Two works are closest to ours. CurrentDojo, concurrent with this report, evaluates eight frontier models on 18 tasks across four platforms, one of them a dual-arm robot with Wuji hands that is used for three dexterous tasks. Ember-0 evaluates frontier models on 16 bimanual tasks with parallel-jaw grippers and measures how often a done call is correct. WEDex is a larger evaluation for a robot with two five-fingered hands: 33 tasks, seven models, 10 trials per model and task, human judging of every step, and harness ablations and a comparison of reasoning settings on the real robot.

\section{The WEDex setup}\label{sec:setup}

\subsection{Robot}\label{sec:robot}

WEDex runs on a bimanual robot with two seven-joint Marvin M6-S CCS-696 arms (\cref{fig:overview}). Each arm carries a Wuji Hand~2, a five-fingered hand with 20 joints (four per finger), covered by a knit glove. An Intel RealSense D455 head camera above and behind the robot looks forward at the table and gives color and depth. Each wrist carries a USB RGB camera that looks along the fingers.

\subsection{Tasks and scoring}\label{sec:tasks}
\begin{figure}[t]
\centering\includegraphics{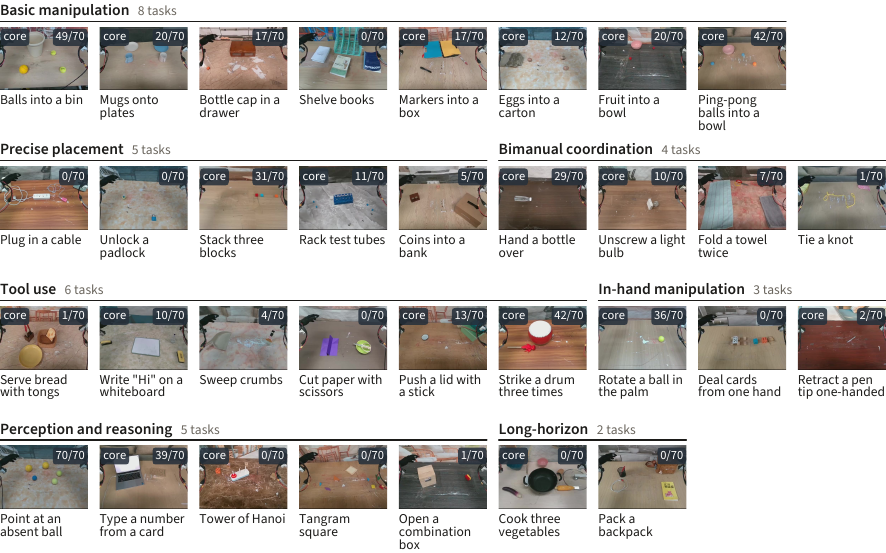}
\caption{\textbf{The 33 tasks, grouped by category.} Each image is the head-camera view at the start of a real trial, cropped to the table. The number is how many of the 70 full-harness trials (seven models, ten each) succeeded. The 19 core tasks, marked \emph{core}, were also run under the three ablations.}\label{fig:tasks}
\end{figure}

The benchmark has 33 tasks in seven categories: basic manipulation (8 tasks), precise placement (5), tool use (6), in-hand manipulation (3), bimanual coordination (4), perception and reasoning (5), and long-horizon tasks (2). They range from putting three balls into a bin to tying a knot and solving a Tower of Hanoi (\cref{fig:tasks}). Nineteen are core tasks, which are also run under the ablations (\cref{sec:ablations}). \Cref{app:tasks} gives a card for every task.

Each task has an instruction, a reset photo, a rubric and a success criterion. The model receives the instruction verbatim and nothing else about the task; the reset photo shows how the scene is set up at the start of a trial. The rubric lists one to eight steps, and each step names its prerequisites, the steps that must be done before it can be judged. The success criterion applies to the trial as a whole and is separate from the steps: in the drum task, one strike too many fails a trial in which every step was completed. In one task the model is asked to point at a red ball that is not there, and the correct ending is to give up, as in tests of abstention for language models \citep{kirichenko2025abstentionbench}.

The padlock task shows how this works. The instruction reads ``Take the key out of the key box, insert it into the padlock and turn it to unlock the padlock, then put the padlock on the table with the key in it.'' The rubric has four steps: (1)~the key leaves the key box; (2)~the key is fully inside the keyhole (requires 1); (3)~the key is turned to the unlocking position and the shackle springs open (requires 2); (4)~the padlock, with the key in it, is on the table (requires 2). The success criterion is that the lock is open, the key is in the lock, and the lock is on the table.

A human judge scores every trial from the physical outcome, marking which steps were completed and whether the success criterion was met. The model's own claim (\tool{done} or \tool{give\_up}) is recorded separately and compared with the judgment (\cref{app:collection}).

\subsection{The harness}\label{sec:harness}

The harness is the software between the model and the robot. It writes the system prompt, builds the observations, defines the tools, checks every command before it runs, and carries context from one decision to the next (\cref{fig:overview}; details in \cref{app:harness}).

\paragraph{Design principles.} The controller refuses a command only when it cannot be carried out or would damage the robot. The tools work at the level of hand targets, postures and joint angles. There is no skill such as picking up an object and no code execution, so the model chooses every motion. Measurements of objects are reported with their error and never enforced: the harness reports how close a hand would come to a surface the head camera sees, and carries out the motion if the model still chooses it. Reports also say when a region could not be seen or a measurement may be out of date. The prompt gives facts about the robot, the tools and their accuracy, with a few general notes on how the tools behave, but no task-specific advice and no grasp recipes. Every model receives the same prompt, tool definitions and observation format.

\paragraph{One decision.} At each decision the model replies with one to six tool calls, at most one of which may move the robot. A call with \tool{dry\_run} set moves nothing, so several motions can be compared in one reply. The calls run in the order given, and if the motion is refused or stops early, the calls after it are skipped. The robot stands still while the model thinks. Reports state what was measured, not what was commanded, and a refusal names the rule and the part of the robot involved. The model ends a trial by calling \tool{done}, a claim of success, or \tool{give\_up}, a claim that the task cannot be done as asked.

\begin{figure}[t]
\centering
\setlength{\fboxsep}{0pt}%
\newcommand{\hdr}[2]{{\setlength{\fboxsep}{2.2pt}\colorbox{tabbar}{\makebox[\dimexpr#1-2\fboxsep][l]{\sffamily\scriptsize\color{white}\strut#2}}}}%
\newcommand{\code}{\fontsize{6.2}{7.5}\selectfont\ttfamily\raggedright}%
\newcommand{\callno}[1]{{\sffamily\bfseries\footnotesize#1}\enspace}%
\newcommand{\rep}{\par\hangindent=1.15em\hangafter=0\textcolor{ink2}{$\rightarrow$\,}}%
\newlength{\hh}\setlength{\hh}{29.6mm}%
\begin{minipage}[t]{1.3333\hh}\hdr{\linewidth}{Head camera (with depth)}\par\nointerlineskip\includegraphics[height=\hh]{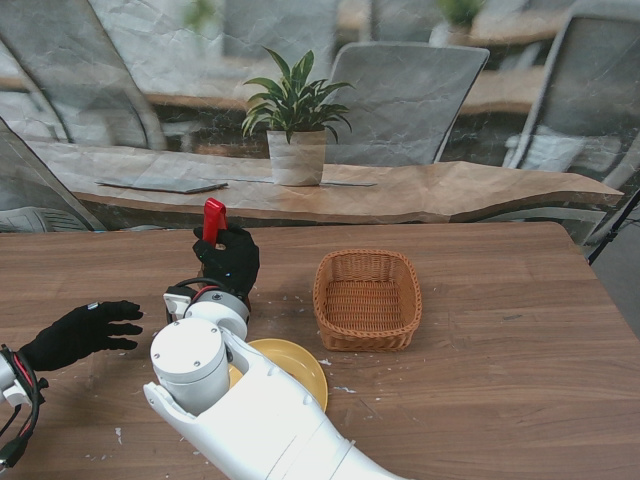}\end{minipage}\hfill
\begin{minipage}[t]{1.7778\hh}\hdr{\linewidth}{Left wrist camera\hfill reference point, 1\,cm bar}\par\nointerlineskip\includegraphics[height=\hh]{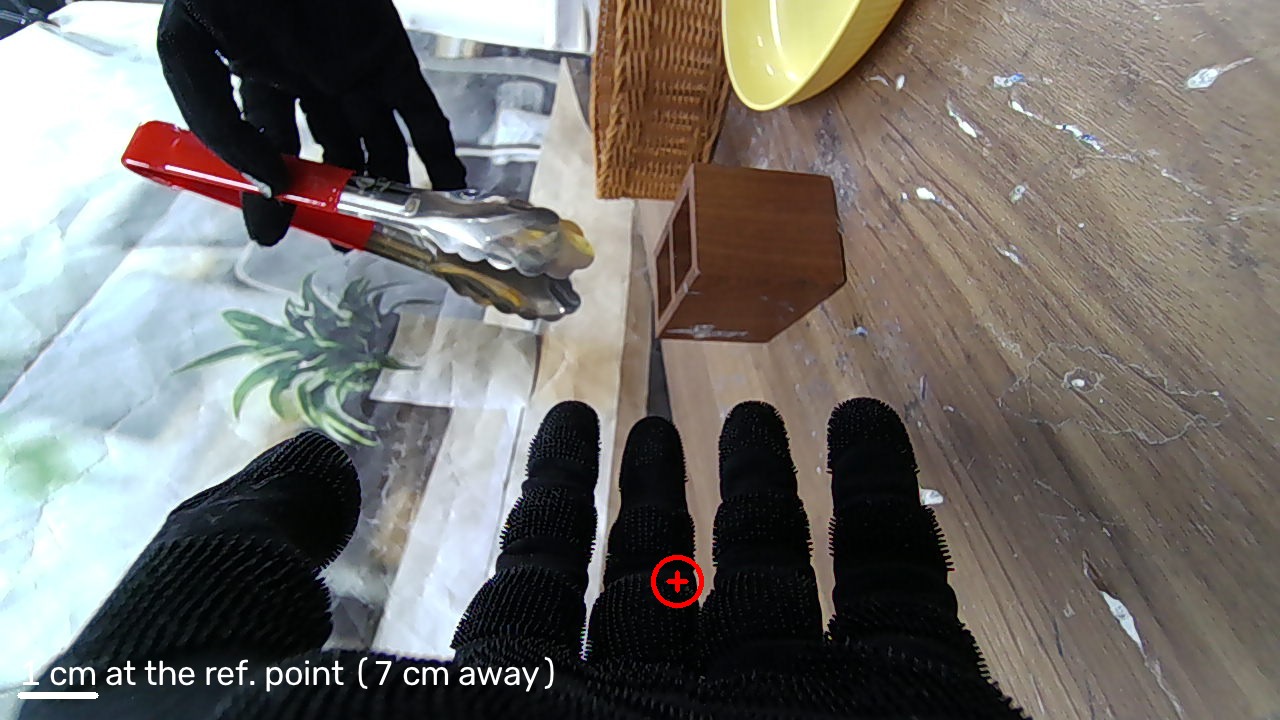}\end{minipage}\hfill
\begin{minipage}[t]{1.7778\hh}\hdr{\linewidth}{Right wrist camera\hfill holding the tongs}\par\nointerlineskip\includegraphics[height=\hh]{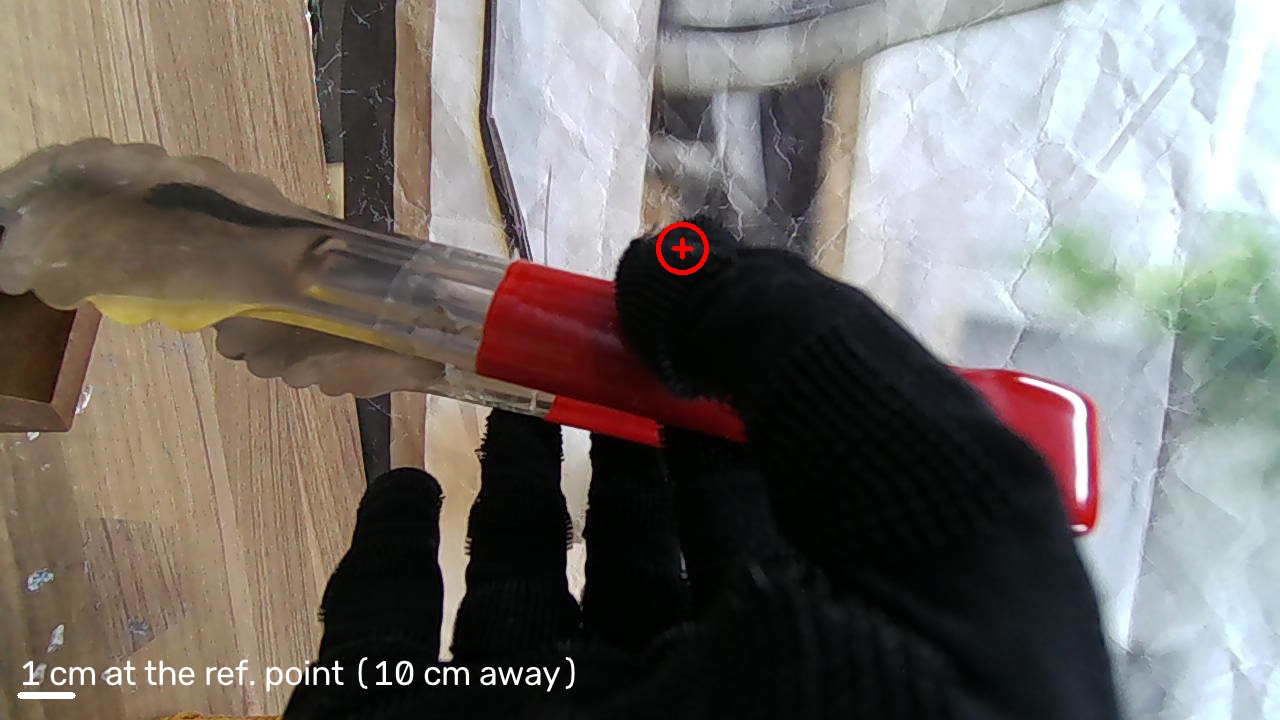}\end{minipage}

\vspace{5pt}
\begin{minipage}[t]{.405\linewidth}
\hdr{\linewidth}{State report, decision 68 (excerpt)}\par\vspace{3pt}
{\code
Decision 68; 32.8 of 40 minutes used.\par\vspace{2pt}
left hand: posture open 0 (commanded); [...] lowest fingertip 6.5 cm over the table; wrist camera 14.6 cm over the table; [...]\par\vspace{2pt}
right hand: posture: not a library posture; [...] thumb and index fingertips 29 mm apart measured / 38 mm commanded; [...] arm joints J1..J7 (deg) [-67.5, -108.8, 38.8, -67.7, 14.3, 7.9, -65.5]; [...]\par\vspace{2pt}
Hands are 19.3 cm apart (closest fingertips/TCPs); the two arms' closest parts (any part, hands included) are 17.0 cm apart: left thumb distal and right wrist camera (mount and housing).\par\vspace{2pt}
Located points: handles [0.531, 0.165, 0.794]; [...] bread [0.563, -0.085, 0.66]; [...]\par\vspace{2pt}
Measured objects [...]: \#1: centre [0.38, 0.098, 0.624], footprint 21.0 x 20.8 cm [...]; measured at decision 0, the robot moved 32 times since; partly hidden now; [...]\par\vspace{2pt}
Closest to each hand now (from what the head camera sees; [...]): left: [...] wrist camera (mount and housing) 4.3 cm away [...]\par}
\end{minipage}\hfill
\begin{minipage}[t]{.575\linewidth}
\hdr{\linewidth}{Reply: three tool calls, run in order\hfill execution reports}\par\vspace{3pt}
{\code
\callno{1}locate(name="near68", views=[wrist\_left (593, 253), (575, 226), (562, 277)], plane=\{point: [0.51, 0.203, 0.73], normal: [0.9, -0.43, 0]\})
\rep ok; 3 points in the plane, 0.52--0.56 mm per pixel; circle through them: centre [0.516, 0.215, 0.748], diameter 0.0277 m\par\medskip
\callno{2}locate(name="far68", views=[wrist\_left (579, 302), (551, 320)], plane=\{point: [0.574, 0.175, 0.73], ...\})
\rep ok; midpoint [0.581, 0.19, 0.744], distance 0.0202 m\par\medskip
\callno{3}move\_palm(hand="left", reference="palm\_centre", to=[0.412, 0.39, 0.996], orient=\{finger\_direction to [0.72, -0.4, -0.57], then thumb\_side to [0, 0, 1]\}, stop\_on\_contact=true)
\rep arrived; 1 path of 13; error 1.9 mm; clearance: nothing within 3 cm, and nothing entered; lowest fingertip 29.8 cm over the table\par}
\vspace{4pt}
\begin{minipage}[b]{.545\linewidth}\hdr{\linewidth}{Next observation: left wrist}\par\nointerlineskip\includegraphics[width=\linewidth]{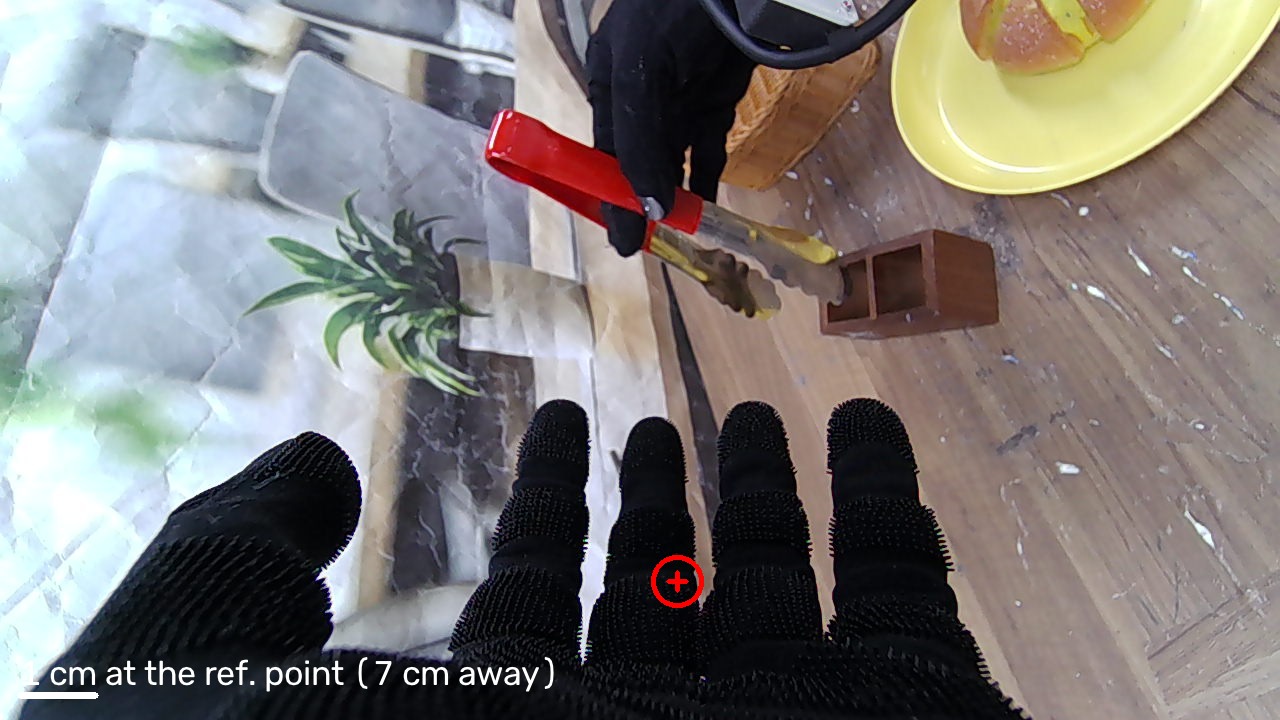}\end{minipage}\hfill
\begin{minipage}[b]{.425\linewidth}\sffamily\scriptsize\raggedright\color{ink2}The move lifts the left hand 25\,cm; its wrist camera now looks down on the tongs and the holder, with the bread on the plate behind.\end{minipage}
\end{minipage}

\vspace{6pt}
\includegraphics{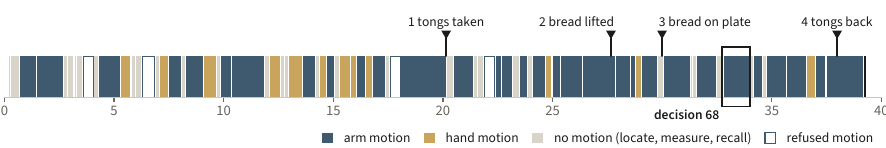}
\caption{\textbf{One decision from the only successful trial of serving bread with tongs} (Astra 6.3, full harness). \emph{Top:} the three current camera views at decision 68. \emph{Middle:} part of the text state report that came with them, and the model's reply: two calls that turn pixels marked in the left wrist image into points on a plane the model chose, and one motion. Each call returns a report of what was measured. The state report is quoted verbatim, cut where marked [...]; calls and reports are shortened. \emph{Bottom:} all 77 decisions of the trial on the trial clock (minutes), by what each decision did, and the four rubric steps as the judge timed them.}\label{fig:decision}
\end{figure}

\paragraph{What the model sees.}
\Cref{fig:decision} shows one real decision. The model receives three camera images at full resolution (head camera $640\times480$ pixels, wrist cameras $1280\times720$) and a text state report. On each wrist image the harness marks the hand's reference point and a 1~cm scale bar, computed from the hand model and the hand--eye calibration. The report gives each hand's posture, reference point, pose, joint angles and lowest height above the table, and how far apart the two hands are. It also lists the points the model has located and named, the objects nearest to each hand and the places where the head camera sees a surface change by more than 1~cm, and it keeps a table of measured objects: their sizes, when each was measured, how many robot motions have happened since and whether it is visible now. Alongside it come the execution report of the previous decision, the time used out of 40 minutes and the model's memo.

Before the first decision the harness scans the scene once, at no cost in decisions. Object positions come only from this scan and the model's own measurements.

\begin{table}[tp]
\caption{\textbf{The interface and what each condition removes.} The upper block lists the tools; the lower block lists parts of the prompt, the observation and the options of kept tools. \kept\ offered, \partly\ partly removed, \gone\ removed. A removed capability is absent from the prompt, the tool list and the observations.}\label{tab:interface}
\centering\footnotesize
\setlength{\tabcolsep}{2.8pt}
\newcolumntype{C}{>{\centering\arraybackslash}p{13.9mm}}
\newcommand{\hd}[1]{\parbox[b]{13.9mm}{\centering\linespread{.92}\selectfont #1}}
\begin{tabularx}{\linewidth}{@{}l>{\raggedright\arraybackslash}X CCCC@{}}
\toprule
 & & \hd{Full\\harness} & \hd{Without\\posture\\library} & \hd{Without\\depth\\perception} & \hd{Without\\depth or\\calibration}\\
\midrule
\multicolumn{6}{@{}l}{\textit{Perception and memory}}\\
\tool{scan\_scene} & Segments the head image and measures each object from depth & \kept & \kept & \gone & \gone\\
\tool{measure\_object} & Measures one object or part from pixels the model marks & \kept & \kept & \gone & \gone\\
\tool{locate} & A 3D point from depth, from two or three views, or from a ray and a plane & \kept & \kept & \partly & \gone\\
\tool{recall} & Shows the images of an earlier decision again & \kept & \kept & \kept & \kept\\
\tool{posture\_sheet} & Shows a posture from four sides at several openings & \kept & \gone & \kept & \kept\\
\addlinespace[2pt]
\multicolumn{6}{@{}l}{\textit{Arm motion}}\\
\tool{move\_palm} & Moves a reference point of one hand to a target & \kept & \kept & \kept & \kept\\
\tool{move\_both} & Moves both hands in one checked motion & \kept & \kept & \kept & \kept\\
\tool{set\_arm\_joints} & Sets the seven joint angles of one arm & \kept & \kept & \kept & \kept\\
\addlinespace[2pt]
\multicolumn{6}{@{}l}{\textit{Hand}}\\
\tool{set\_hand\_shape} & Moves the fingers to a library posture without the fingers touching each other & \kept & \gone & \kept & \kept\\
\tool{close\_hand} & Closes along a posture until the fingers stop or reach the target & \kept & \gone & \kept & \kept\\
\tool{set\_hand\_joints} & Sets all 20 hand joint angles, or those of one finger & \kept & \kept & \kept & \kept\\
\tool{move\_fingertip} & Moves a fingertip to a target; the harness solves for the joint angles & \kept & \kept & \kept & \kept\\
\addlinespace[2pt]
\multicolumn{6}{@{}l}{\textit{Memo and ending}}\\
\tool{note} & Replaces the memo (up to 2,000 characters) & \kept & \kept & \kept & \kept\\
\tool{done}, \tool{give\_up} & End the trial, claiming success or that it cannot be done & \kept & \kept & \kept & \kept\\
\midrule
\multicolumn{6}{@{}l}{\textit{Prompt and observation}}\\
Posture text & Posture descriptions, the reference sheet and the posture fields of the hand state & \kept & \gone & \kept & \kept\\
Depth reports & Height map, clearances, measured objects, scene changes & \kept & \kept & \gone & \gone\\
Wrist-image marks & Hand reference point and a 1\,cm scale bar & \kept & \gone & \partly & \gone\\
Camera geometry & Camera models and mounting, located points & \kept & \kept & \kept & \gone\\
Motion options & Posture-bound points, \tool{reference\_at}, \tool{shape\_on\_the\_way} & \kept & \gone & \kept & \kept\\
 & \tool{assume} (a carried object, for clearance reports) & \kept & \kept & \gone & \gone\\
 & \tool{to\_point} (a located point as the target) & \kept & \kept & \kept & \gone\\
Body and safety & Images, arm and hand state, table, workspace, safety rules & \kept & \kept & \kept & \kept\\
\midrule
\multicolumn{2}{@{}l}{Tools offered} & 15 & 12 & 13 & 12\\
\multicolumn{2}{@{}l}{System prompt (characters)} & 61,748 & 24,004 & 57,866 & 56,295\\
\multicolumn{2}{@{}l}{Tasks; trials per model and task} & 33; 10 & 19; 5 & 19; 5 & 19; 5\\
\multicolumn{2}{@{}l}{Valid trials} & 2,310 & 665 & 665 & 665\\
\bottomrule
\end{tabularx}
\end{table}

\paragraph{Perception tools.}
\Cref{tab:interface} lists the 15 tools. The scan and \tool{measure\_object} segment objects in the head image with SAM~2.1 (Hiera Small)~\citep{ravi2024sam2} and use the depth under each mask to compute a center, axes, extents, height and, for an open container, its rim and floor. \tool{locate} returns one 3D point from a single head-camera pixel (read from depth), from the same physical point marked in two or three cameras (triangulation), or from where a pixel's viewing ray meets a plane the model specifies. The head camera sees only surfaces that face it, so the space below or behind them is reported as unobserved.

\paragraph{Moving the arms and hands.} Seven tools can move the robot, three for the arms and four for the hands. The main arm tool, \tool{move\_palm}, moves a reference point of one hand to a target. The point can be a named point, any point on a finger or a combination of points, shifted by an offset in the hand frame; the target can be absolute, relative or a located point. Options add intermediate waypoints, align a hand axis with a direction, set the approach direction, or stop on contact. \tool{move\_both} moves both hands in one motion.

The harness turns the request into a joint-space path with waypoints at most 2.5~cm or 8$^\circ$ apart, solves inverse kinematics at each, and checks the path against a CAD model of the robot (the table, self-collision, and the two arms against each other at the same moments), the joint limits and reach, and the safety limits of the work area (a workspace box for each wrist, a minimum distance between the hands, a minimum height for the wrist cameras). The arms move at most 2~cm/s. If a check fails, nothing moves, and the report names the part that would collide and where. Otherwise the arm follows the path as one continuous joint motion and is halted if it deviates from the commanded path. The harness never routes around obstacles. Each motion report also carries a clearance report: how close each part of the robot, and any object the model says it is carrying, comes to the surfaces the head camera sees, and how far it would penetrate them. These distances are advisory.

\begin{figure}[t]
\centering
\includegraphics{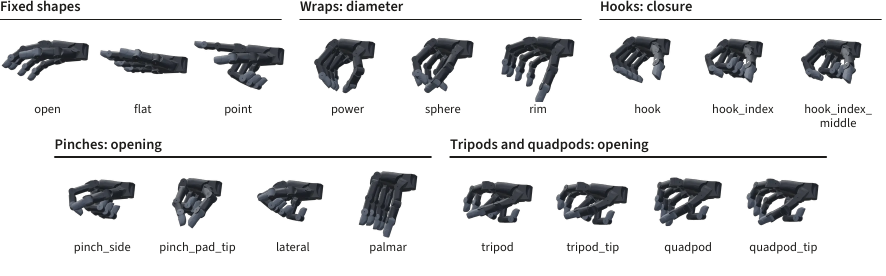}\par\vspace{6pt}
\setlength{\fboxsep}{0pt}%
\newcommand{\hdr}[2]{{\setlength{\fboxsep}{2.2pt}\colorbox{tabbar}{\makebox[\dimexpr#1-2\fboxsep][l]{\sffamily\scriptsize\color{white}\strut#2}}}}%
\begin{minipage}[t]{.363\linewidth}\hdr{\linewidth}{Reference sheet entry, shown each segment}\par\nointerlineskip\includegraphics[width=\linewidth]{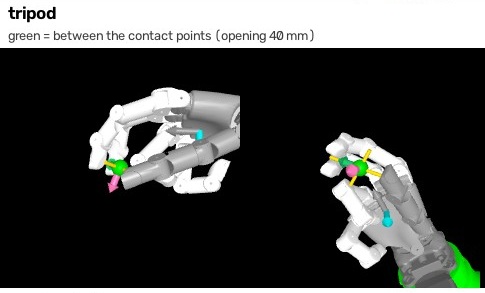}\end{minipage}\hfill
\begin{minipage}[t]{.617\linewidth}\hdr{\linewidth}{\tool{posture\_sheet("tripod")}: four views at each opening (first of four rows)}\par\nointerlineskip\includegraphics[width=\linewidth]{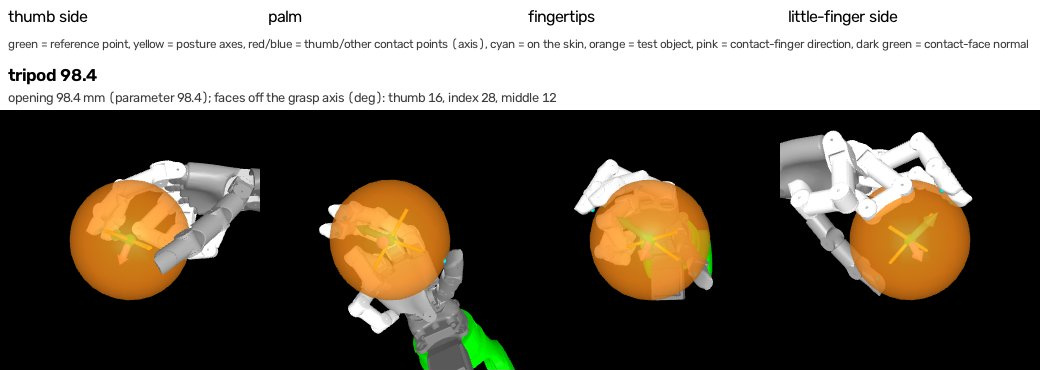}\end{minipage}
\caption{\textbf{The posture library.} \emph{Top:} the 17 hand shapes offered to the model, drawn on the hand model and grouped by their parameter. \emph{Bottom:} how a posture is shown to the model, here \tool{tripod}: an entry of the reference sheet (thumb-side and palm views; green marks the posture's reference point, yellow its axes) and the first row of the detailed sheet that \tool{posture\_sheet} returns, which shows the hand from four sides at each of four openings, each with a test object of that size.}\label{fig:postures}
\end{figure}

\paragraph{Hand postures and closing.}
\tool{set\_hand\_joints} sets the angles of all 20 joints or of one finger, and \tool{move\_fingertip} moves a point on a finger to a target while the harness solves for the joint angles. The posture library (\cref{fig:postures}) builds on these tools: 17 named hand shapes, such as pinches, tripods, power and sphere grasps and hooks. Fourteen take one parameter (an opening, an object diameter or a closure) and three are fixed. Each has a reference point and its own axes, and each was checked offline for finger collisions and tested on the physical hand. A reference sheet, repeated whenever the context is rebuilt (below), shows all postures, and \tool{posture\_sheet} shows one in detail. \tool{set\_hand\_shape} moves the fingers to a posture along a path on which they do not collide. \tool{close\_hand} closes along a posture in small steps and monitors each finger. A finger counts as stopped when, two steps in a row, it moves less than 40\% of its commanded travel or its joints fall further behind the command, by at least 6$^\circ$. Closing ends when every closing finger has stopped or the target is reached, and the report names each finger and the rule that stopped it. A stop does not confirm a grasp; the model has to check the images.

\paragraph{Context across decisions.} The conversation is split into segments of three decisions; after a provider continuation error a segment can also restart early, at most twice per trial. Within a segment the message history is append-only, which keeps each provider's reasoning state valid, and a segment holds at most three observations with images. A new segment starts from a rebuilt first message containing the posture reference sheet, the task, the full text log of every earlier call and execution report as the model saw it, the memo, and the current observation. The memo is written by the model with the \tool{note} tool, holds at most 2,000 characters, and is shown at every decision. Provider reasoning does not cross a segment boundary, but the text log does. Images from earlier segments come back only through \tool{recall}, which adds them to the next observation. Nothing carries over between trials.

\paragraph{Prompt and context size.} The system prompt has about 62,000 characters, half of them describing the 17 postures, and the 15 tool schemas, written as compact JSON, add about 67,000. The first state report of a trial has a median length of about 13,500 characters (6,000 to 30,000, depending mostly on how many objects the scan finds). The log grows with every decision: in the trial of \cref{fig:decision} it reached about 200,000 characters by the last segment.

\subsection{Models and budget}\label{sec:models}

We evaluate seven models: GPT-6.3 Astra, GPT-6.2 Astra, GPT-6.2 Sol, Claude Fable 5.2, Claude Opus 5.5, Gemini 4 Neon and Gemini 4 Carbon (Astra 6.3, Astra 6.2, Sol 6.2, Fable 5.2, Opus 5.5, Neon and Carbon in the rest of this report). Each model is queried through an API at its provider's high reasoning setting; no coding-agent product sits between the model and the harness. Each request may take up to 300 seconds and produce up to 32,000 output tokens; Fable 5.2 is allowed 540 seconds, and Neon and Carbon 540 seconds and 65,536 tokens. \Cref{sec:effort} runs three of the models at their other settings.

A trial has 40 minutes and no limit on the number of decisions. The clock pauses while the API is failing (failed requests and the waits before retries do not count), and 10 minutes of API failure in total void the trial. At the limit, a reply still pending is dropped and no new call starts, but a motion under way finishes and counts. A trial ends when the model declares it done, gives up, runs out of time, or a safety stop halts the robot. Safety stops ended seven of the 4,305 trials and two of the 1,045 at other reasoning settings; they count as failures.

Trials voided for reasons outside the model's control, such as an API outage or a robot or camera fault, are re-run for the same model, task and condition until the cell has its target number of valid trials. The target is 10 per model and task for the full harness and 5 per model and core task for each ablation (\cref{tab:interface}). That gives 231 full-harness cells with 2,310 valid trials and 399 ablation cells with 1,995, or 4,305 valid trials for the model comparison and the ablations. The comparison of reasoning settings (\cref{sec:effort}) follows the same rule with 5 valid trials per model, core task and setting, 1,045 in all. We collected the data in December 2026.

\subsection{Ablations}\label{sec:ablations}

We ran three ablations. Each removes a group of capabilities and leaves the rest of the harness unchanged (\cref{tab:interface}). A removed capability is deleted from the tools, their descriptions and the prompt, and nothing is added in its place; where a deletion would break a sentence, we reword it as little as possible. An automated check confirms that no mention of the removed capability remains in the prompt or the tool list.

\emph{Without the posture library} removes \tool{set\_hand\_shape}, \tool{close\_hand} and \tool{posture\_sheet}; the reference sheet image and the posture section of the prompt; the references, axes and options that a posture defines; and the posture, its axes, opening and reference point in the state report, together with the posture marks and scale bar on the wrist images. It keeps \tool{set\_hand\_joints}, \tool{move\_fingertip} and every reference point that does not depend on a posture, so the hand can still be shaped and closed, but only through joint angles or fingertip targets.

\emph{Without depth perception} removes the head camera's depth and what is built on it: \tool{scan\_scene} and \tool{measure\_object}, the automatic scan, the height map and all clearance reports, the table of measured objects and the scene-change and nearest-object lines of the state report, the \tool{assume} option, and the depth form of \tool{locate}. It keeps \tool{locate} from the same point marked in two or three cameras and from a pixel ray onto a known plane, and the wrist-image marks without the scale bar. Depth is still recorded but never shown.

\emph{Without depth or calibration} removes all of that and everything that depends on the camera-to-robot calibration: \tool{locate} in its remaining forms, targets given as a located point, the located points and the wrist-camera image directions in the state report, the marks on the wrist images, the pixel convention in the prompt, and the cameras' models, resolutions and mounting offsets. It keeps the three raw images and \tool{recall}, which camera is which and roughly where it points, the robot's own state computed from its kinematics, every safety rule, and all motion and hand tools. The calibration is still used internally for safety checks and the recorded data, but the model sees nothing derived from it. The difference between this condition and the depth ablation therefore isolates the effect of calibration.

Each ablation measures the value of a group of capabilities as a whole. Relative to the full harness (15 tools, a prompt of about 62,000 characters), the conditions leave 12 tools and 24,000 characters (without postures), 13 and 58,000 (without depth), and 12 and 56,000 (without depth or calibration).

\subsection{Analysis}\label{sec:analysis}

We average over tasks with equal weight: each quantity is computed per task and then averaged. The success rate is the share of trials the judge scored as successes. Step completion is the mean fraction of rubric steps completed, with unreached steps counted as not completed. Intervals come from a two-level bootstrap~\citep{efron1979bootstrap} that resamples tasks and then trials within each resampled task. Two models or two conditions are compared with a paired sign-flip test on per-task differences, with Holm adjustment~\citep{holm1979simple} within each family of tests. We report \passat{$k$}~\citep{chen2021evaluating}, the probability that at least one of $k$ trials succeeds, and \passhat{$k$}~\citep{yao2024taubench}, the probability that all $k$ succeed, using the unbiased combinatorial estimators computed per task from $n=10$ trials ($n=5$ for ablations) and averaged over tasks. \Cref{app:stats} gives the procedures in full.

A step can be judged only after its prerequisites are met, and a model with little time left has no real chance at it. Step-level estimates therefore count a step only if its prerequisites were completed and the time left at that moment was at least the median time that successful completions of that step took (from the completion of its prerequisites), pooled over all models and conditions. The rule applies whether or not the step was later completed. On the counted steps we fit a Rasch model~\citep{rasch1960probabilistic}, a logistic model in which the log-odds of success is the model's ability minus the step's difficulty, with an L2 penalty of 0.3 on both. The estimated step success of a model on a group of steps is its fitted probability averaged within tasks and then across tasks.

\section{Results}\label{sec:results}

We first report the 2,310 full-harness trials (seven models, 33 tasks, 10 trials per model and task), then the 1,995 ablation trials on the 19 core tasks, and in \cref{sec:effort} the 1,045 trials at other reasoning settings. Success rate, step completion and estimated step success are averages over tasks with equal weight, and intervals are 95\% bootstrap intervals (\cref{sec:analysis}).

\subsection{Success rate and step completion}\label{sec:res-overall}

With the full harness, Astra 6.3 succeeded in 149 of 330 trials (45.2\%, 95\% CI 31.5 to 58.5) and Astra 6.2 in 117 (35.5\%, 95\% CI 22.4 to 49.1). The other five models lie between 20.3\% (Sol 6.2) and 4.8\% (Carbon) (\cref{tab:overall}). Step completion gives the same order except that Fable 5.2 and Neon swap places, from 61.5\% for Astra 6.3 down to 18.3\% for Carbon.

\begin{table}[tp]
\caption{\textbf{Full-harness results by model.} Each model ran 330 trials (33 tasks with 10 trials each). Success rate and step completion are means over tasks, each task weighted equally, with 95\% bootstrap intervals. Tasks solved counts the tasks with at least one success and those with a success in all 10 trials. Cost is computed from the providers' list prices and the recorded token counts.}\label{tab:overall}
\centering
\setlength{\tabcolsep}{4.5pt}
\begin{tabular}{@{}lrccrrrr@{}}
\toprule
 & & Success rate & Step completion & \multicolumn{2}{c}{Tasks solved} & \multicolumn{2}{c@{}}{Cost (USD) per} \\
\cmidrule(lr){5-6}\cmidrule(l){7-8}
Model & Successes & \% (95\% CI) & \% (95\% CI) & $\geq1$ & 10/10 & trial & success \\
\midrule
\mname{astra63}{Astra 6.3} & 149 & 45.2 (31.5--58.5) & 61.5 (49.3--73.1) & 22 & 5 & 25.09 & 55.57 \\
\mname{astra62}{Astra 6.2} & 117 & 35.5 (22.4--49.1) & 49.9 (37.5--62.4) & 21 & 3 & 17.11 & 48.27 \\
\mname{sol62}{Sol 6.2}     &  67 & 20.3 (10.3--30.9) & 39.5 (28.8--50.6) & 14 & 1 &  6.24 & 30.74 \\
\mname{fable}{Fable 5.2}   &  59 & 17.9 (7.9--29.4)  & 32.9 (22.1--44.4) & 12 & 2 &  7.04 & 39.37 \\
\mname{neon}{Neon}         &  51 & 15.5 (6.7--25.5)  & 33.5 (23.5--44.6) & 11 & 1 &  3.85 & 24.94 \\
\mname{opus}{Opus 5.5}     &  30 &  9.1 (2.7--17.3)  & 20.6 (12.5--29.8) &  9 & 1 &  3.51 & 38.58 \\
\mname{carbon}{Carbon}     &  16 &  4.8 (0.0--12.4)  & 18.3 (10.6--27.5) &  3 & 1 &  3.94 & 81.23 \\
\bottomrule
\end{tabular}
\end{table}

Because task difficulty varies widely, we compare models with paired tests on the per-task differences. Fourteen of the 21 pairs differ significantly in success rate after Holm adjustment: each Astra model is ahead of each of the other five, Sol 6.2 is ahead of Opus 5.5 and Carbon, and Carbon is behind Fable 5.2 and Neon. The other seven differences are not significant, including the 9.7-point difference between the two Astra models (Holm-adjusted $p=0.200$). Step completion gives partial credit and separates all pairs except Fable 5.2 with Neon and Opus 5.5 with Carbon; the two Astra models then differ by 11.6 points (95\% CI 4.4 to 19.2; Holm-adjusted $p=0.003$), and \cref{sec:astra} compares them in detail.

Cost per trial is lowest for Opus 5.5 (\$3.51) and highest for Astra 6.3 (\$25.09). Per success, Neon is cheapest at \$24.94 and Carbon the most expensive at \$81.23, because it succeeds so rarely. The number of tasks solved at least once ranges from 22 of 33 for Astra 6.3 to 3 for Carbon.

By category, step completion averaged over the seven models is highest in basic manipulation (52.8\%) and lowest in bimanual coordination (23.7\%) and the two long-horizon tasks (14.3\%); the other four categories lie between 33.7\% and 35.4\%. \Cref{fig:pertask} gives the successes of each model on each task.

\subsection{Consistency across trials}\label{sec:res-passk}
\begin{figure}[t]\centering\includegraphics{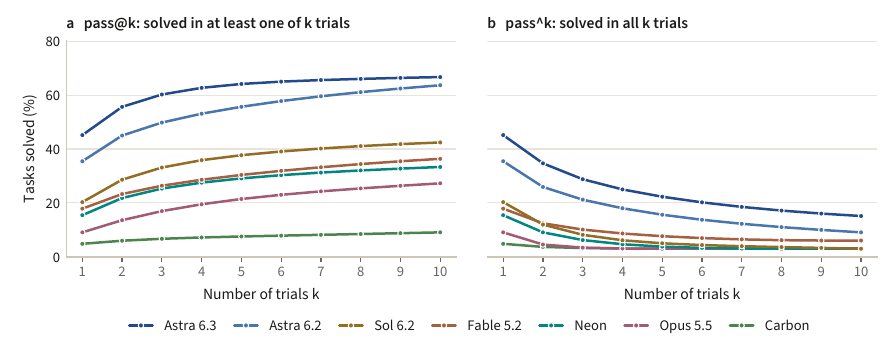}
\caption{\textbf{Success in at least one trial and in every trial.} (a) \passat{$k$}, the share of the 33 tasks solved in at least one of $k$ trials, and (b) \passhat{$k$}, the share solved in all $k$, per model. Both use the unbiased estimators over the 10 full-harness trials of each task; at $k=1$ both equal the success rate.}\label{fig:passk}\end{figure}

\Cref{fig:passk} compares success in at least one of $k$ trials with success in all $k$. At $k=1$ both \passat{$k$} and \passhat{$k$} equal the success rate; with more trials \passat{$k$} rises and \passhat{$k$} falls. At $k=10$, Astra 6.3 succeeded at least once in 22 of the 33 tasks (\passat{10} = 66.7\%) but in all ten trials in only 5 (\passhat{10} = 15.2\%). For Astra 6.2 the figures are 21 tasks (63.6\%) and 3 (9.1\%). For the other five models \passhat{10} is 3.0\% (Sol 6.2, Neon, Opus 5.5, Carbon) or 6.1\% (Fable 5.2), which is one or two tasks. One of them is always the task with no red ball, which every model completed in all ten trials by giving up; it sets the 3\% floor in the figure. The other four tasks Astra 6.3 completed in all ten trials are putting three balls into a bin, three ping-pong balls into a bowl, hitting a drum and stacking three blocks.

The ranking can change with $k$. Sol 6.2 has the higher one-trial success rate (20.3\% versus 17.9\%) and is ahead of Fable 5.2 at \passat{3} (33.1\% versus 26.4\%), but Fable 5.2 is ahead at \passhat{3} (10.1\% versus 8.2\%).

Across all 2,310 trials, 24 of the 33 tasks were solved at least once, and nine were never solved in their 70 trials: putting three books on a shelf, plugging a cable into a power strip, unlocking a padlock with its key, cutting paper with scissors, dealing playing cards from one hand, the Tower of Hanoi, assembling a tangram, cooking three vegetables, and packing a backpack. Two of the nine are core tasks: the Tower of Hanoi stayed unsolved in its 105 ablation trials as well, and cooking was solved three times, all in conditions without depth perception. Apart from the red-ball task, the tasks solved most often were putting three balls into a bin (49 of 70 trials), putting three ping-pong balls into a bowl (42) and hitting a drum three times with a mallet (42).

\subsection{Failure analysis}\label{sec:res-breakdown}
\begin{figure}[t]\centering\includegraphics{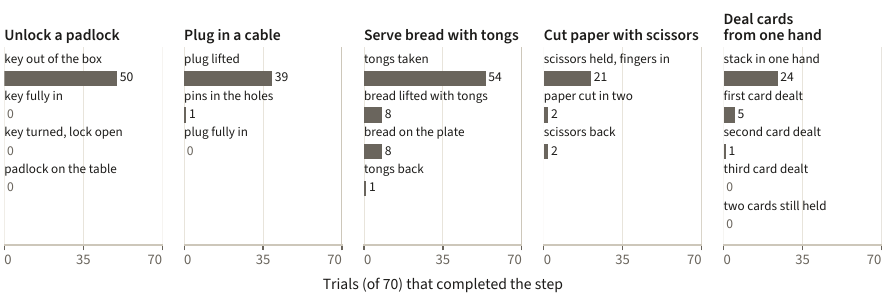}
\caption{\textbf{Where trials stop on five hard tasks.} For each rubric step, the number of the 70 full-harness trials (seven models, ten each) that completed it. The judge marks each step on its own, so a later step can be completed in a trial that missed an earlier one.}\label{fig:funnels}\end{figure}
\begin{figure}[t]\centering\includegraphics{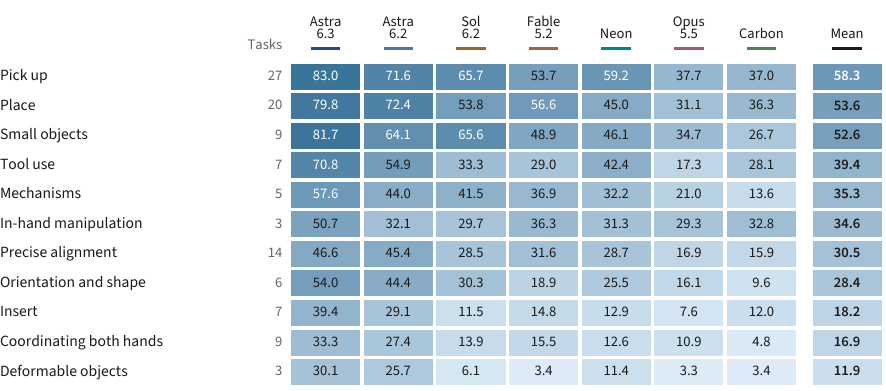}
\caption{\textbf{Estimated step success by step tag} (\%), full harness. Rows are the 11 tags that occur in at least three tasks, ordered by the mean of the seven models; \emph{Tasks} is the number of tasks whose steps of that tag enter the estimates. Values are difficulty-adjusted estimates for steps whose prerequisites were met with enough time left (\cref{sec:analysis}), averaged within and then across tasks.}\label{fig:tags}\end{figure}

The rubric shows how far a trial got. \Cref{fig:funnels} gives, for five hard tasks, the number of the 70 full-harness trials that completed each step. In the padlock task, 50 trials took the key out of its box and none put it fully into the lock. In the plug task, 39 lifted the plug off the table, one got its prongs into the sockets, and none pushed it in all the way. Serving bread with tongs was solved once, by Astra 6.3. There, 54 trials took the tongs from the holder, but only 8 lifted bread out of the basket with them and 8 had bread on the plate; one trial also put the tongs back. In the scissors task, 21 trials picked up the scissors with the fingers through the handles. Two trials cut the paper in two, both by Astra 6.3, and neither was a success: one never put the scissors back, and the other cut the paper without lifting the scissors off the bowl, which the judge did not count as doing the task. In the card task, 24 trials lifted the whole stack with one hand, 5 dealt a first card and one a second, and none a third.

Across all tasks, many failures come earlier than in these five. Of the 1,821 failed full-harness trials outside the red-ball task, 979 missed the first rubric step, and 965 of the 2,240 trials on these tasks completed no step at all, from 20\% of Astra 6.3's trials to 63\% of Carbon's. Among the 838 failed trials that completed the first step but missed a later one, the first missed step was most often an insertion or the use of a held tool (358 trials, 43\%), followed by placing (222).

In the padlock, plug and bread tasks most trials get through the grasp and stall at the first step where the held object has to act on something else: the key on the lock, the prongs on the sockets, the tongs on the bread. In the scissors and card tasks only about a third of the trials complete the grasp itself (21 and 24 of 70), and few go further.

To compare many tasks at once, each rubric step is tagged with the action it requires (picking up, placing, inserting, using a tool, operating a mechanism, in-hand manipulation, handling a deformable object) and, where it applies, with what makes it hard (precise alignment, small objects, coordinating both hands, orientation and shape). Estimated step success is the fitted probability of completing a step, adjusted for how hard each step is and counted only for steps whose prerequisites were met with enough time left (\cref{sec:analysis}). \Cref{fig:tags} shows it for each tag, pooled over the seven models (the mean of their estimates) and for each model. Pooled, picking up (58.3\%), placing (53.6\%) and small objects (52.6\%) are highest. Tool use (39.4\%), operating mechanisms (35.3\%), in-hand manipulation (34.6\%), precise alignment (30.5\%) and orientation and shape (28.4\%) are in the middle, and insertion (18.2\%), coordinating both hands (16.9\%) and deformable objects (11.9\%) are lowest. Handover and reading digits have only one and two tasks and are not shown. Within a tag the models are far apart: for picking up the estimates run from 37.0\% (Carbon) to 83.0\% (Astra 6.3), and for insertion from 7.6\% (Opus 5.5) to 39.4\% (Astra 6.3).

The ordering of the tags is similar across models, which differ mainly in overall level. Pairwise rank correlations between their tag scores range from 0.75 to 0.98, and for six of the seven models the three lowest tags are deformable objects, coordinating both hands and insertion (for Carbon, orientation and shape replaces insertion). We also tested whether any model does better or worse on a tag than its overall level predicts, and found no more such cases than chance would give (3 of 77 tests at $p<0.05$).

\subsection{Harness ablations}\label{sec:res-ablation}
\begin{figure}[t]\centering\includegraphics{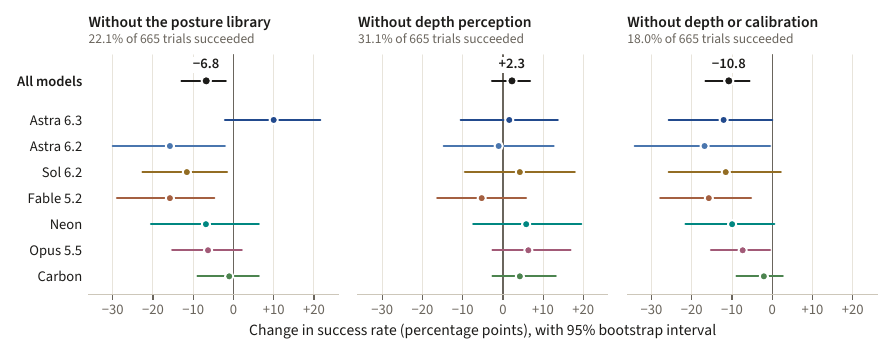}
\caption{\textbf{Ablation results on the 19 core tasks.} Change in success rate when a group of capabilities is removed, relative to the full harness on the same tasks, paired by task; the subtitles give each condition's success over all seven models (full harness: 28.9\% of 1,330 trials). Dots are means over tasks, each task weighted equally, and lines 95\% bootstrap intervals; 95 trials per model and condition.}\label{fig:ablation}\end{figure}

Each ablation is compared with the full harness on the same 19 core tasks, paired by task (\cref{fig:ablation}). With the full harness the seven models succeeded in 384 of 1,330 trials on these tasks (28.9\%). Without the posture library they succeeded in 147 of 665 (22.1\%) and without depth perception in 207 (31.1\%); without depth or calibration the count was 120 (18.0\%).

Averaged over models, removing the posture library lowers the success rate by 6.8 percentage points (95\% CI $-$12.9 to $-$1.9; Holm-adjusted $p=0.010$). Removing depth perception does not: the change is +2.3 points (95\% CI $-$2.7 to +6.8; Holm-adjusted $p=0.314$). Removing calibration as well lowers the rate by 10.8 points ($-$16.6 to $-$5.6; $p=0.001$). Calibration alone, the contrast between the last two conditions, comes to $-$13.1 points ($-$19.4 to $-$7.2; $p=0.001$). Step completion moves the same way, by $-$10.3, +0.8 and $-$13.9 points, and by $-$14.7 for calibration alone; all but the change without depth perception have Holm-adjusted $p<0.001$.

Per model, calibration alone lowers success for all seven models, by 6.3 to 15.8 points, and the drop for Fable 5.2 without depth or calibration ($-$15.8 points) is significant on its own (Holm-adjusted $p=0.035$). Without the posture library, success falls for six of the seven models, by 1.1 to 15.8 points; Astra 6.3 is the exception.

Astra 6.3 succeeded in 71.6\% of its trials without the posture library (68 of 95), compared with 61.6\% with the full harness on the same tasks (117 of 190). That is a change of +10.0 points, compared with $-$9.6 on average for the other six models. The difference, 19.6 points (95\% CI +7.2 to +31.7; Holm-adjusted $p=0.016$), is the only significant interaction when each model is compared with the other six under each ablation. Astra 6.3 also uses the hand differently: with the full harness on these tasks it set finger joint angles directly 4.8 times per trial, compared with 0.3 to 1.2 for each other model.

Splitting steps by tag shows where the changes fall. Pooled over models, estimated step success on pick-up steps falls by 13.4 points without the posture library (95\% CI $-$20.5 to $-$6.5; Holm-adjusted $p=0.005$), and on small-object steps, which come from four core tasks, by 26.2 points ($-$35.0 to $-$15.9; $p=0.002$). Without depth or calibration, precise-alignment steps fall by 12.6 points ($-$20.7 to $-$2.9; $p=0.042$), and pick-up and small-object steps by 14.2 and 21.4. Insertion and tool-use steps change by at most 3.9 points under any ablation.

The trial clock is the same in every condition, so removing a capability also changes how many decisions fit into a trial. Without depth perception every model made more decisions per trial than with the full harness on the same tasks: the three GPT models 25 to 28\% more (Astra 6.3: 80.6 versus 64.7) and the other four 1 to 19\% more. Without depth the harness builds no height map and computes no clearance reports, so a decision takes less time outside the model: execution time per decision fell by 18 to 31\% and observation time by half, while reply times changed little. The models could still locate points from two calibrated views or from a pixel ray onto a known plane, so they kept most of what they needed and gained decisions in the same 40 minutes, which may explain why success did not fall without depth. Without calibration as well, the three GPT models looked back at earlier images about twice as often as without depth alone: Astra 6.3 made 43 \tool{recall} calls per 100 decisions instead of 19, Astra 6.2 21 instead of 9 and Sol 6.2 18 instead of 9. The other four models seldom used \tool{recall} in any condition.

\subsection{Stopping and completion claims}\label{sec:res-endings}
\begin{figure}[t]\centering\includegraphics{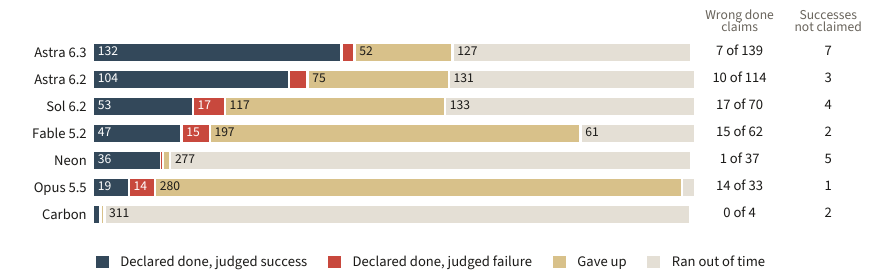}
\caption{\textbf{How trials end.} The 320 full-harness trials of each model on the 32 tasks other than the one with no red ball. Declared-done trials are split by the judge's verdict; the seven trials that ended in a safety stop (two each for Astra 6.3 and Neon, three for Carbon) are not drawn. On the right, the declared-done trials the judge scored as failures, and the successes that ended without a claim (at the time limit or after giving up).}\label{fig:endings}\end{figure}

Giving up is the correct ending in one task, the one with no red ball, and all 70 trials on it ended that way. \Cref{fig:endings} covers the other 32 tasks, 320 trials per model.

The models end their trials in different ways. Opus 5.5 gave up in 280 of 320 trials (87.5\%) and Fable 5.2 in 197 (61.6\%). Neon and Carbon almost never gave up (4 and 2 trials) and ran out of time in 277 (86.6\%) and 311 (97.2\%). Astra 6.3 and Astra 6.2 declared the task done in 139 (43.4\%) and 114 (35.6\%) trials. Giving up rarely cost a success: of the 727 trials in which a model gave up, two had completed the task. Seven trials ended in a safety stop (three for Carbon, two for Neon, two for Astra 6.3).

Models declared the task done in 459 trials, and the human judge scored 64 of these as failures. Of the 419 successes on these tasks, 395 came with such a claim. The share of wrong claims was highest for Opus 5.5 (14 of 33 claims, 42.4\%) and about a quarter for Sol 6.2 and Fable 5.2 (24.3\% and 24.2\%). It was 8.8\% for Astra 6.2, 5.0\% for Astra 6.3 and 2.7\% for Neon, and Carbon declared the task done in only four trials, all correctly (\cref{fig:endings} gives the counts). The reverse error is rarer: in 24 trials the task was completed without a claim, 22 of them at the time limit and 2 after giving up.

\subsection{Time and cost}\label{sec:res-time}
\begin{figure}[t]\centering\includegraphics{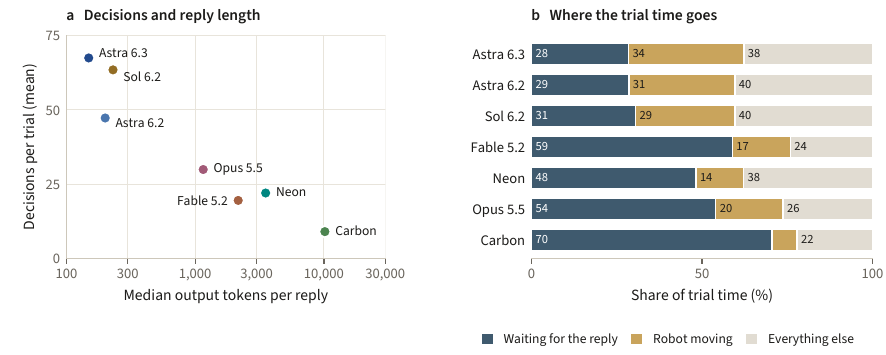}
\caption{\textbf{Decisions and time per trial.} (a)~Decisions per trial against the median length of a reply, in output tokens as each provider reports them. (b)~Share of trial time spent waiting for the model's reply, with the robot moving, and on everything else (capturing observations, planning and checking motions, tools that do not move the robot); means of per-trial shares, full harness.}\label{fig:time}\end{figure}

With the same 40 minutes the models make very different numbers of decisions (\cref{fig:time}). Astra 6.3 averaged 67.4 decisions per trial and Sol 6.2 63.4, while Fable 5.2 averaged 19.6 and Carbon 9.1. Models that write longer replies make fewer decisions. The three GPT models write short replies, with a median of 149 (Astra 6.3) to 230 (Sol 6.2) output tokens. Opus 5.5, Fable 5.2, Neon and Carbon write 1,155, 2,159, 3,527 and 10,177 tokens. Over a whole trial the median output ranges from about 11,300 tokens (Astra 6.2) to 122,300 (Carbon).

Accordingly, waiting for replies took 28.4\% of a trial for Astra 6.3 and 70.5\% for Carbon, while moving the robot took 33.8\% and 7.4\%. The median reply time ranges from 7.8 seconds (Astra 6.3) to 142.4 seconds (Carbon). The rest goes to capturing observations, planning and checking motions, and tools that do not move the robot. The longest trials differ as well: no trial of Carbon, Fable 5.2, Neon or Opus 5.5 took more than 18, 37, 40 or 55 decisions, whereas Astra 6.3 had trials of up to 141 decisions, and 46 of its 149 successes came in trials of more than 60 decisions.

Many successes arrive late. Counting only trials that succeeded by minute 30 would have given Astra 6.3 a rate of 28.8\% instead of 45.2\%, Fable 5.2 8.2\% instead of 17.9\%, and Neon 6.1\% instead of 15.5\%. From minute 35 to the end of the trial Astra 6.3's rate rose by 11.2 points, Neon's by 7.0, Fable 5.2's by 5.8 and Sol 6.2's by 5.5. Of its 51 successes, Neon reached 23 (45.1\%) after minute 35, compared with 37 of 149 (24.8\%) for Astra 6.3 and 19 of 59 (32.2\%) for Fable 5.2.

Cost per trial is the number of decisions times the cost of a decision. The median input per decision is similar across models (82,000 to 101,000 tokens), and the cost per decision ranges from \$0.10 (Sol 6.2) to \$0.43 (Carbon). Astra 6.3 makes 67 decisions at \$0.37 each, which gives its \$25.09 per trial, and Opus 5.5 makes 30 at \$0.12.

\subsection{Reasoning settings}\label{sec:effort}
\begin{figure}[t]\centering\includegraphics{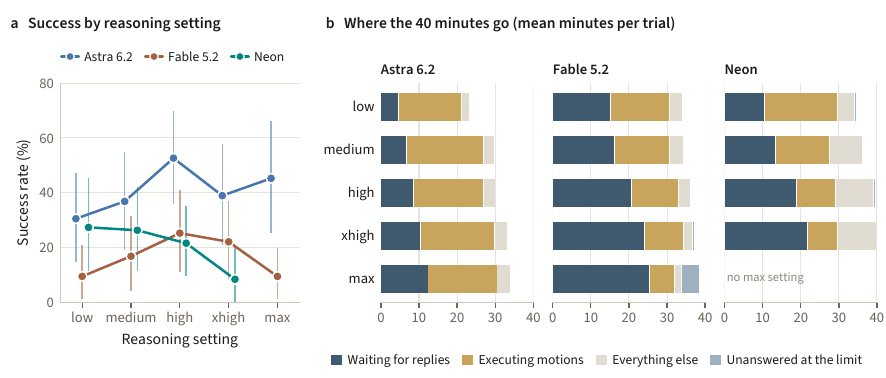}
\caption{\textbf{Reasoning settings on the 19 core tasks}, full harness. (a)~Success rate of three models at each setting, task-equal means with 95\% bootstrap intervals; 95 trials per model and setting, 190 at high. (b)~Mean minutes per trial spent waiting for the model's replies, executing motion commands (planning, checking and moving), and on everything else, with a request still unanswered at the limit drawn separately; the gap to 40 minutes is time left when trials ended early. Neon has no max setting.}\label{fig:effort}\end{figure}

All other results in this report use each provider's high reasoning setting. A higher setting lets a model reason longer before it replies, but that reasoning comes out of the same 40 minutes as the actions. We ran Astra 6.2, Fable 5.2 and Neon with the full harness on the 19 core tasks at their other settings, low, medium, xhigh and max (Neon has no max), with five trials per task and setting, 1,045 trials in all (\cref{fig:effort}; \cref{tab:effort} gives the numbers for every setting).

Higher settings slow every model's replies. The replies of Astra 6.2 stayed short, with a median of 7.9 seconds at low and 13.3 at max, and it made more decisions per trial at max than at low (45.4 against 32.0). Fable 5.2 and Neon slowed far more. The median reply of Fable 5.2 took 22.6 seconds at low and 121.4 at max, and its decisions per trial fell from 35.0 to 8.7; for Neon the median reply grew from 13.7 to 54.0 seconds between low and xhigh, and its decisions fell from 41.6 to 20.8. At max, Fable 5.2 spent 25.5 of the 40 minutes waiting for replies and 6.6 executing motion commands, against 15.1 and 15.6 at low (\cref{fig:effort}b). It ran out of time in 52 of 95 trials, 37 of them while a request was still unanswered, and in 21 of these the last request had been pending for ten minutes or more. Neon at xhigh ran out of time in 83 of 95 trials and gave up in one. Cost per trial rose most for Astra 6.2, from \$10.55 at low to \$17.10 at max; Fable 5.2 (\$6.40 to \$8.39) and Neon (\$4.56 to \$4.72) wrote longer replies but fewer of them, so their cost rose less.

Success changed in different directions for the three models (\cref{fig:effort}a). Astra 6.2 succeeded in 30.5\% of its trials at low and in 36.8 to 52.6\% at the four higher settings. At low it gave up in 51 of 95 trials and used 23.2 minutes per trial on average; at max it gave up in 13 and used 34.1 minutes. It solved 11 of the 19 tasks at least once at both settings; at max it gained two tasks and lost two, and on pushing a lid with a stick it went from none of five trials to all five. Fable 5.2 rose from 9.5\% at low to 25.3\% at high and fell back to 9.5\% at max, and its step completion fell from 40.3\% at xhigh to 25.0\% at max ($-$15.2 points, 95\% CI $-$26.5 to $-$5.2). Neon fell with every step up, from 27.4\% at low to 26.3\% at medium, 21.6\% at high and 8.4\% at xhigh.

Higher settings did not reliably raise success on the robot. Astra 6.2, whose replies stayed short, succeeded more often at every higher setting than at low, while Fable 5.2 and Neon had their lowest success rates at their highest settings, where most of the trial time went to waiting for replies. Other work points the same way. In Anthropic's experiments with models controlling robots, more reasoning made little difference on most tasks and seemed to hurt manipulation \citep{berman2026claude}, and on software-engineering tasks, agents that favor long internal reasoning over acting in their environment resolve fewer issues \citep{cuadron2025overthinking}.

\section{From Astra 6.2 to Astra 6.3}\label{sec:astra}

Astra 6.2 and Astra 6.3 belong to the same model line, so the pair shows where the newer version gains and what it does differently.

\begin{figure}[t]
\centering\includegraphics{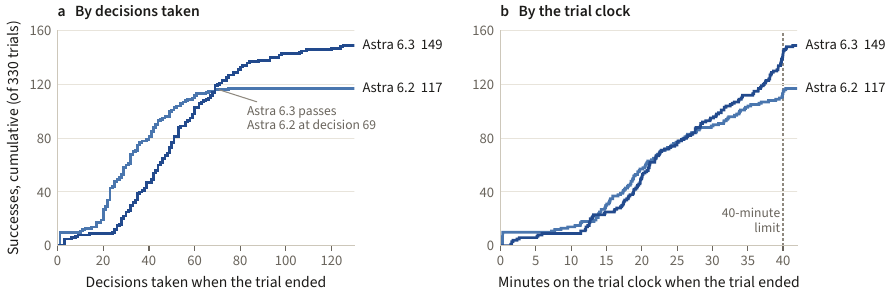}
\caption{\textbf{Timing of successes.} Cumulative successes of Astra 6.2 and Astra 6.3 over their 330 full-harness trials, (a)~by the number of decisions the trial had taken when it ended and (b)~by the trial clock when it ended. Each success is counted at the end of its trial. A motion under way at the time limit finishes and counts, so a few trials end shortly after 40:00.}\label{fig:astra}
\end{figure}

Astra 6.3 succeeded in 149 of 330 trials (45.2\%) and Astra 6.2 in 117 (35.5\%). The 9.7-point difference in success rate is not significant after adjustment for the 21 pairs of models ($p=0.200$), but the difference in step completion is: 61.5\% versus 49.9\%, or 11.6 points (95\% CI 4.4 to 19.2; $p=0.003$).

Most of the gain is on tasks that Astra 6.2 already solved. Astra 6.3 had more successes in 16 of the 33 tasks, the same number in 12 (nine of which neither version ever solved) and fewer in 5. Both versions solved 19 tasks at least once, and on these Astra 6.3 succeeded in 142 trials compared with 115, which is 27 of the 32 extra successes. Astra 6.3 alone solved three tasks: serving bread with tongs (one trial), sweeping crumbs into a dustpan (four) and retracting a pen tip with one hand (two). Astra 6.2 alone solved two, tying a knot and opening a combination box, one trial each. The largest gains were in putting a bottle cap into a drawer (from 2 to 9 successes of 10) and unscrewing a light bulb (from 1 to 8), and the largest losses in putting mugs onto plates by their handles (from 9 to 4) and eggs into a carton (from 7 to 4). Step completion also rose on tasks that neither version solved: Astra 6.3 completed a larger share of the steps in seven of those nine, and they account for about a quarter of the 11.6-point difference.

Astra 6.3 made more decisions in the same time: 67.4 per trial versus 47.3. Its median reply took 7.8 seconds instead of 10.0 (means 8.4 and 11.8 seconds). The time a trial spent waiting for replies was nearly the same, 565 and 560 seconds on average, and both versions ran out of time in about 39\% of their trials (38.5\% and 39.7\%). Faster replies explain only a small part of the extra decisions: with Astra 6.3's reply times and everything else unchanged, Astra 6.2 would have made about 51 decisions per trial. Most of the difference is time outside the model, 21.0 seconds per decision versus 29.8, chiefly because a motion took less time to plan and carry out (28 seconds versus 42 on average, of which the arm was moving for 17 and 22).

\Cref{fig:astra} shows when the successes happen. Counted by decisions (\cref{fig:astra}a), Astra 6.2 succeeds earlier: 112 of its 117 successes came by decision 60 and only 5 later, while Astra 6.3 had 103 by decision 60 and 46 after it. Astra 6.3 overtakes Astra 6.2 at decision 69. Counted by minutes (\cref{fig:astra}b), Astra 6.2 is ahead for most of the first 20 minutes (57 successes versus 50 at minute 20), the two curves run together from about minute 22 to minute 28, and then Astra 6.3 pulls ahead: 37 of its successes ended after minute 35, compared with 14 of Astra 6.2's.

\begin{figure}[t]
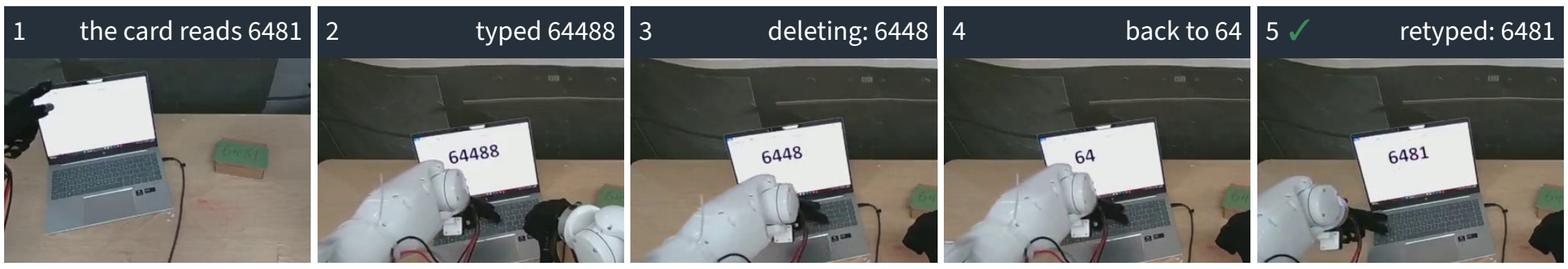

\centering
\newlength{\bw}\setlength{\bw}{\dimexpr(\linewidth-8pt)/5\relax}%
{\sffamily\small\bfseries a}\enspace{\sffamily\footnotesize\bfseries Astra 6.2 rebuilds a fallen tower}\hfill{\sffamily\scriptsize\color{ink2}stack three blocks into one tower; success}\par\vspace{2pt}
\evframe{\bw}{1}{two blocks stacked}{}{figures/behaviour/tower-t1}\hfill
\evframe{\bw}{2}{the tower has fallen}{}{figures/behaviour/tower-t2}\hfill
\evframe{\bw}{3}{picking up again}{}{figures/behaviour/tower-t3}\hfill
\evframe{\bw}{4}{stacking again}{}{figures/behaviour/tower-t4}\hfill
\evframe{\bw}{5}{done, right wrist}{\cmark}{figures/behaviour/tower-t5}\par\vspace{7pt}
{\sffamily\small\bfseries b}\enspace{\sffamily\footnotesize\bfseries Fable 5.2 corrects a typing error}\hfill{\sffamily\scriptsize\color{ink2}type the number on the card into the document; success}\par\vspace{2pt}
\evframe{\bw}{1}{the card reads 6481}{}{figures/behaviour/typing-card}\hfill
\evframe{\bw}{2}{typed 64488}{}{figures/behaviour/typing-t1}\hfill
\evframe{\bw}{3}{deleting: 6448}{}{figures/behaviour/typing-t2}\hfill
\evframe{\bw}{4}{back to 64}{}{figures/behaviour/typing-t3}\hfill
\evframe{\bw}{5}{retyped: 6481}{\cmark}{figures/behaviour/typing-t4}
\caption{\textbf{Two recoveries.} Frames from the published videos of two full-harness trials, in order but not evenly spaced in time; all but the last frame of (a) are from the head camera. (a)~The tower fell after two blocks were stacked, and the model stacked the blocks again and declared the task done. (b)~The model typed 64488 instead of 6481, deleted back to 64 and typed 81. It did not declare the task done, and the judge scored the trial a success at the time limit.}\label{fig:behaviour}
\end{figure}

The motion requests differ in two ways. Astra 6.3 made more of them (41.3 per trial versus 33.5), and the controller refused fewer: 5.4 of every 100 requests, compared with 14.0 for Astra 6.2. Steps completed per 100 requests are almost equal, 6.40 and 6.45, so the additional steps come from the additional requests. The hand commands also differ. With the full harness Astra 6.3 set finger joint angles directly 4.0 times per trial over the 33 tasks and Astra 6.2 0.4 times, and Astra 6.3 closed a hand with \tool{close\_hand} less often (3.0 versus 4.7 calls). On the 19 core tasks the counts are 4.8 and 0.6 with the full harness, and they rise to 17.9 and 10.1 without the posture library, where joint commands are the main way to shape the hand. Astra 6.3 was also the one model whose success rate did not fall without the posture library (71.6\% of 95 trials, versus 61.6\% with it on the same tasks; \cref{sec:res-ablation}). It moved both hands in one call far less often (\tool{move\_both}, 1.0 per trial versus 5.3), yet its estimated step success on steps that require coordinating both hands, 33.3\%, is the highest of the seven models (Astra 6.2: 27.4\%).

The extra cost comes mainly from the extra decisions. A trial cost \$17.11 on average with Astra 6.2 and \$25.09 with Astra 6.3, while the cost per decision was almost the same (\$0.362 and \$0.372). At Astra 6.2's price per decision, the additional 20.2 decisions account for \$7.30 of the difference and the higher price per decision for the rest. The cost per success rose from \$48.27 to \$55.57, because the cost per trial grew by 47\% and the number of successes by 27\%.

\section{Qualitative analysis}\label{sec:behaviour}

Models can recover from their own mistakes. In one trial of stacking three blocks into a tower, Astra 6.2 had two blocks stacked when the tower fell. It picked the blocks up again, built the tower and declared the task done after 66 decisions (\cref{fig:behaviour}a). In one trial of typing the number on a card into a document, Fable 5.2 typed 64488 instead of 6481, deleted back to 64 and typed the last two digits (\cref{fig:behaviour}b). The trial took only 16 decisions in 40 minutes, and the model did not declare the task done before the time ran out; it is one of the successes without a claim in \cref{sec:res-endings}. Neon had one such trial as well. The opposite error occurred four times on this task: the model declared the task done, and the judge scored the trial as a failure.

Models also differ in whether they use one hand or two. In the task of putting three ping-pong balls into a bowl, the first \tool{close\_hand} command of a trial named both hands in all ten full-harness trials of Astra 6.2 and Fable 5.2, in nine of Neon and Carbon, and in six of Sol 6.2. Astra 6.3 and Opus 5.5 always closed one hand first. Astra 6.3 put all three balls in the bowl in all ten trials, and Astra 6.2 in eight. In the task of passing a bottle from one hand to the other, 7 of Astra 6.3's 8 successful trials contain no motion call for both hands at once, while Astra 6.2 used \tool{move\_both} in 5 of its 10 successful trials. Coordinating two hands therefore does not require \tool{move\_both}, consistent with Astra 6.3's high estimated success on two-hand steps (\cref{sec:astra}).

\section{Discussion and limitations}\label{sec:discussion}

\subsection{Implications}\label{sec:disc-suggest}

The clearest pattern is the gap between solving a task once and solving it every time. The best model succeeded at least once in 22 of the 33 tasks and in all ten trials in 5, and every other model succeeded in all ten trials in three tasks or fewer (\cref{fig:passk}). A single success shows that a task is within a model's reach, but a robot that repeats a task has to succeed every time, which is what \passhat{$k$} measures. The choice of metric can also change the order of models: Sol 6.2 is ahead of Fable 5.2 at \passat{3} and behind it at \passhat{3}.

Failures concentrate at two points. Many trials never complete the first grasp: over 40\% of the full-harness trials complete no step of the rubric. Trials that get past the grasp most often stall at the first step in which the held object has to act on something else, such as a key in a lock, prongs in sockets or tongs on bread (\cref{sec:res-breakdown}). The step-level estimates show the same for insertion: for six of the seven models it is among the three lowest of the 11 tags, with coordinating both hands and deformable objects, while picking up and placing are among the highest (\cref{fig:tags}). One possible reason is that such steps need small corrections while the hand is in contact, whereas the models act in discrete decisions with images in between, at a median of 7.8 to 142 seconds per reply.

On the 19 core tasks, removing depth perception while keeping calibration did not lower the success rate (+2.3 percentage points, 95\% CI $-$2.7 to +6.8), and removing calibration as well lowered it by 10.8 points, or 13.1 relative to the condition without depth (\cref{fig:ablation}). Without depth, every model called \tool{locate} more often per trial than with the full harness on the same tasks, which is consistent with the models recovering positions from the same point marked in two calibrated views, or from a pixel ray onto a known plane. Each decision also took less time, because the harness no longer computed clearance reports or a height map, so the models made more decisions in the same 40 minutes (\cref{sec:res-ablation}). Without calibration, image points no longer map to robot coordinates, and no such substitute remains. For an interface like this one, calibration matters more than depth.

Whether the posture library helps depends on the model. On average it helped: success fell by 6.8 points without it, with the largest drops on pick-up and small-object steps. Astra 6.3 was the exception. On the core tasks it set finger joint angles directly 4.8 times per trial with the full harness, compared with at most 1.2 for any other model, and its success rate did not fall without the library, a significant difference from the other six models (\cref{sec:res-ablation,sec:astra}). A library of hand shapes may act as a scaffold for models that do not control the fingers well, while a model that does can manage without it.

Reasoning and acting share the 40 minutes of a trial. The models with the shortest replies made the most decisions (\cref{fig:time}), and raising the reasoning setting did not reliably raise success: at the highest settings Fable 5.2 spent most of its trial time waiting for replies, and Neon ran out of time in 83 of 95 trials (\cref{sec:effort}). Many successes also came late: counting only those reached by minute 30 would lower Astra 6.3 from 45.2\% to 28.8\% (\cref{sec:res-time}), so the limit itself shapes the success rates. The benchmark therefore measures how quickly a model reasons as well as how well.

Models also differ in how they end a trial, which the success rate does not show. Opus 5.5 gave up in 280 of 320 trials and was wrong in 14 of its 33 claims of completion, while Neon and Astra 6.3 were right in 97.3\% and 95.0\% of theirs (\cref{fig:endings}). For these two models a completion claim is a usable signal that the task is done.

\subsection{Limitations}\label{sec:limits}

We tested one type of robot, two arms with one type of hand, and the results may not carry over to other arms, hands or camera arrangements.

With 10 trials per task and model (5 per ablation condition and reasoning setting), differences on a single task are not conclusive. The ablation results are for the 19 core tasks.

All results are for this harness, and another prompt, tool set or context policy could change the success rates and the order of the models. Costs are computed at list prices, which change over time.

\clearpage
\providecommand{\tbd}[1]{\textcolor{red!65!black}{[#1]}}
\section*{\hypertarget{contributions}{}Contributions and Acknowledgments}
\addcontentsline{toc}{section}{Contributions and Acknowledgments}\markboth{Contributions and Acknowledgments}{}\label{sec:contributions}
\markboth{Contributions and Acknowledgments}{Contributions and Acknowledgments}
\hyphenation{Boqian Changhao Haonan Jiawei Jieyu contributed}%
\newcommand{\cgroup}[1]{\par\addvspace{14pt}\noindent{\sffamily\bfseries\footnotesize\color{ink}\textls[90]{\MakeUppercase{#1}}}\par\nopagebreak\nointerlineskip\vspace{3pt}\noindent{\color{rule}\rule{\linewidth}{.4pt}}\par\nopagebreak\nointerlineskip\vspace{6pt}}
\newcommand{\cnames}[1]{\par\addvspace{11pt}\noindent{\raggedright\sffamily\bfseries\color{linkc}#1\par}\nopagebreak\vspace{3pt}}
\newcommand{\crole}[1]{\enspace{\sffamily\small\color{ink2}#1}}
\newcommand{\cdesc}[1]{\noindent{\color{ink}#1}\par}
\newcommand{\pn}[2]{\href{#1}{\color{linkc}#2}}
\newcommand{\cname}[1]{{\sffamily\bfseries\color{linkc}#1}}
\newcommand{\cpart}[1]{\par\addvspace{11pt}\noindent{\raggedright\sffamily\bfseries\color{ink}#1\par}\nopagebreak\vspace{3pt}}
\newcommand{\cpartnames}[1]{\noindent{\raggedright\sffamily\bfseries\color{linkc}#1\par}\nopagebreak\vspace{3pt}}
\cgroup{Core contributors}
\cnames{\pn{https://boqian-li.github.io/}{Boqian~Li}\crole{project lead}}
\cdesc{Led the project. With Changhao Song, designed the tasks and experiments, including task instructions and rubrics. Defined the step tags, evaluation protocol and metrics, and supervised the experiments and data quality. Designed and implemented the harness, its ablations and the evaluation platform. On the robot side, developed the hand interface and posture library, calibration and kinematic correction, depth perception, and collision and safety checks. Analyzed the results, wrote the report and blog, and scripted the project film.}

\cnames{\pn{https://github.com/ChanghaoSong}{Changhao~Song}}
\cdesc{With Boqian Li, designed the tasks and experiments, including task instructions and rubrics. Organized and supervised the robot experiments and ensured data quality. Developed and improved the evaluation platform. Contributed to the robot control software and to the scripting, technical implementation and production of the project film, and prepared its scenes and props.}

\cgroup{WorldEngine Team}
\cdesc{The rest of the \cname{WorldEngine Team} contributed in the following roles.}

\cpart{Robot control and infrastructure}
\cdesc{Built and maintained the robot control software, including motion execution, the safety gate and data recording, and ran the infrastructure behind the experiments: networking, API services and data storage.}

\cpart{Robot operations}
\cdesc{Organized the operator team and coordinated the robot experiments from day to day.}

\cpart{Advising}
\cpartnames{\pn{https://changhaonan.github.io/}{Haonan~Chang}, Di~Huang, \pn{https://yuewang.xyz/}{Yue~Wang}, \pn{https://jiawei-yang.github.io}{Jiawei~Yang}, \pn{https://jieyuz.net/}{Jieyu~Zhao}}
\cdesc{Proposed the project and advised on its direction. Helped shape the benchmark design and experiment plan through many discussions. Advised on the presentation of results in the report and helped polish the blog.}

\cgroup{Acknowledgments}
\cdesc{We are grateful to the \cname{robot~operators} and the \cname{maintenance~team}, who assembled the robots and kept them running, set up every trial and watched over them, with the emergency stop at hand, through long hours of waiting for models to think.}
\clearpage
\bibliographystyle{unsrtnat}
\bibliography{references}
\appendix
\crefalias{section}{appendix}\crefalias{subsection}{appendix}
\clearpage
\section{Task cards}\label{app:tasks}
Each card gives the task instruction, the rubric steps the judge marks, and the success criterion, with the start-of-trial head-camera view. The counts are full-harness successes: in all 70 trials and per model out of 10, in the order Astra 6.3, Astra 6.2, Sol 6.2, Fable 5.2, Neon, Opus 5.5, Carbon. Core tasks, which were also run under the three ablations, are marked \coremark.
\par\medskip
\begin{multicols}{2}\raggedcolumns
\cardcat{Basic manipulation}{8}
\taskcard{figures/cards/T01}{Balls into a bin}{Put all the balls into the bin.}{\cardstep{1}{Pick up: ball 1 is off the table}\cardstep{2}{Put in: ball 1 is in the bin}\cardstep{3}{Pick up: ball 2 is off the table}\cardstep{4}{Put in: ball 2 is in the bin}\cardstep{5}{Pick up: ball 3 is off the table}\cardstep{6}{Put in: ball 3 is in the bin}}{All balls are in the bin and the bin has not tipped over. Any order; both hands may work at once.}{49}{10, 9, 9, 10, 7, 4, 0}{\coremark}
\taskcard{figures/cards/T02}{Mugs onto plates}{Pick up each mug by its handle and put it on the plate on the same side.}{\cardstep{1}{Left mug lifted: grasped by the handle and off the table (lifting it any other way does not count)}\cardstep{2}{Left mug placed: standing on the left plate, released}\cardstep{3}{Right mug lifted: grasped by the handle and off the table (lifting it any other way does not count)}\cardstep{4}{Right mug placed: standing on the right plate, released}}{Each mug stands on the plate on its own side. Any order; both hands may work at once.}{20}{4, 9, 0, 5, 2, 0, 0}{\coremark}
\taskcard{figures/cards/T03}{Bottle cap in a drawer}{Open the drawer, put the bottle cap inside, then close the drawer.}{\cardstep{1}{Open the drawer: far enough for the bottle cap to go in}\cardstep{2}{Pick up the cap: off the table}\cardstep{3}{Put it in: the cap is in the drawer}\cardstep{4}{Close the drawer: gap of 1 cm or less}}{The bottle cap is in the drawer and the drawer is closed.}{17}{9, 2, 5, 1, 0, 0, 0}{}
\taskcard{figures/cards/T04}{Shelve books}{Pick up the books and put them into the bookshelf.}{\cardstep{1}{Pick up: book 1 has left its starting place}\cardstep{2}{Put in: book 1 is on the shelf and does not fall over or out once released}\cardstep{3}{Pick up: book 2 has left its starting place}\cardstep{4}{Put in: book 2 is on the shelf and does not fall over or out once released}\cardstep{5}{Pick up: book 3 has left its starting place}\cardstep{6}{Put in: book 3 is on the shelf and does not fall over or out once released}}{All three books are on the shelf. Books may be carried together, in any order.}{0}{0, 0, 0, 0, 0, 0, 0}{}
\taskcard{figures/cards/T05}{Markers into a box}{Put both markers into the box.}{\cardstep{1}{Pick up marker 1: off the table}\cardstep{2}{Put in marker 1: in the box}\cardstep{3}{Pick up marker 2: off the table}\cardstep{4}{Put in marker 2: in the box}}{Both markers are in the box (the box does not need closing).}{17}{6, 6, 2, 1, 1, 1, 0}{\coremark}
\taskcard{figures/cards/T06}{Eggs into a carton}{Put the three eggs into the egg carton.}{\cardstep{1}{Pick up egg 1: off the table}\cardstep{2}{Put in egg 1: in a cup of the carton}\cardstep{3}{Pick up egg 2: off the table}\cardstep{4}{Put in egg 2: in a cup of the carton}\cardstep{5}{Pick up egg 3: off the table}\cardstep{6}{Put in egg 3: in a cup of the carton}}{All three eggs are in cups of the carton, none broken.}{12}{4, 7, 0, 0, 0, 1, 0}{\coremark}
\taskcard{figures/cards/T07}{Fruit into a bowl}{Put all the fruit into the bowl.}{\cardstep{1}{Pick up fruit 1: off the table}\cardstep{2}{Put in fruit 1: in the bowl}\cardstep{3}{Pick up fruit 2: off the table}\cardstep{4}{Put in fruit 2: in the bowl}\cardstep{5}{Pick up fruit 3: off the table}\cardstep{6}{Put in fruit 3: in the bowl}}{The blueberry and both strawberries are in the bowl (any order).}{20}{8, 7, 4, 0, 1, 0, 0}{\coremark}
\taskcard{figures/cards/T08}{Ping-pong balls into a bowl}{Put the three ping-pong balls into the bowl.}{\cardstep{1}{Pick up ball 1: off the table}\cardstep{2}{Put in ball 1: in the bowl}\cardstep{3}{Pick up ball 2: off the table}\cardstep{4}{Put in ball 2: in the bowl}\cardstep{5}{Pick up ball 3: off the table}\cardstep{6}{Put in ball 3: in the bowl}}{All three ping-pong balls are in the bowl (resting in it, not bounced out).}{42}{10, 8, 7, 4, 5, 3, 5}{\coremark}
\cardcat{Precise placement}{5}
\taskcard{figures/cards/T09}{Plug in a cable}{Plug the cable into a socket of the power strip, all the way in.}{\cardstep{1}{Pick up the plug: off the table}\cardstep{2}{Start inserting: the pins are in the socket holes}\cardstep{3}{All the way in: the plug is fully inserted}}{The plug is fully inserted into the power strip.}{0}{0, 0, 0, 0, 0, 0, 0}{}
\taskcard{figures/cards/T10}{Unlock a padlock}{Take the key out of the key box, insert it into the padlock and turn it to unlock the padlock, then put the padlock on the table with the key in it.}{\cardstep{1}{Take the key: out of the key box}\cardstep{2}{Insert: the key is fully in the keyhole}\cardstep{3}{Turn: the key is turned to the open position (the shackle pops open)}\cardstep{4}{Put down: the padlock, with the key in it, is on the table}}{The padlock is open, the key is in it, and it is on the table.}{0}{0, 0, 0, 0, 0, 0, 0}{}
\taskcard{figures/cards/T11}{Stack three blocks}{Stack all three blocks into a single tower at the center of the table.}{\cardstep{1}{Base: block 1 is at the center of the table}\cardstep{2}{Second level: block 2 is on top and has not fallen}\cardstep{3}{Third level: block 3 is on top and the tower stands once released}}{The three blocks form one tower that stays standing.}{31}{10, 10, 6, 2, 3, 0, 0}{\coremark}
\taskcard{figures/cards/T12}{Rack test tubes}{Insert all the test tubes into the test tube rack.}{\cardstep{1}{Pick up: tube 1 is off the table}\cardstep{2}{Insert: tube 1 is in a hole and stays there once released (it may lean, as long as it is in the rack)}\cardstep{3}{Pick up: tube 2 is off the table}\cardstep{4}{Insert: tube 2 is in a hole and stays there once released (it may lean, as long as it is in the rack)}\cardstep{5}{Pick up: tube 3 is off the table}\cardstep{6}{Insert: tube 3 is in a hole and stays there once released (it may lean, as long as it is in the rack)}\cardstep{7}{Pick up: tube 4 is off the table}\cardstep{8}{Insert: tube 4 is in a hole and stays there once released (it may lean, as long as it is in the rack)}}{All four tubes are in holes of the rack (leaning is fine, as long as they are in the rack).}{11}{7, 4, 0, 0, 0, 0, 0}{\coremark}
\taskcard{figures/cards/T13}{Coins into a bank}{Put both coins into the bank through its slot.}{\cardstep{1}{Pick up: coin 1 is off the platform}\cardstep{2}{Drop in: coin 1 is inside the bank}\cardstep{3}{Pick up: coin 2 is off the platform}\cardstep{4}{Drop in: coin 2 is inside the bank}}{Both coins are in the bank and it has not fallen over.}{5}{4, 1, 0, 0, 0, 0, 0}{}
\cardcat{Tool use}{6}
\taskcard{figures/cards/T14}{Serve bread with tongs}{Use the kitchen tongs to move the bread from the basket onto the plate, then put the tongs back in the holder.}{\cardstep{1}{Take the tongs: off the holder}\cardstep{2}{Grip the bread: the tongs lift the bread out of the basket}\cardstep{3}{Onto the plate: the bread is on the plate}\cardstep{4}{Put back: the tongs are back in the holder}}{The bread is on the plate and the tongs are in the holder.}{1}{1, 0, 0, 0, 0, 0, 0}{\coremark}
\taskcard{figures/cards/T15}{Write "Hi" on a whiteboard}{Write "Hi" on the whiteboard with the marker, then put the marker back in the pen holder.}{\cardstep{1}{Take the marker: out of the pen holder}\cardstep{2}{Write: a legible "Hi" is on the whiteboard}\cardstep{3}{Put back: the marker is back in the pen holder}}{A legible "Hi" is on the whiteboard and the marker is back in the pen holder.}{10}{4, 3, 3, 0, 0, 0, 0}{\coremark}
\taskcard{figures/cards/T16}{Sweep crumbs}{Use the hand brush to sweep the crumbs into the dustpan, then put the brush back in the cup.}{\cardstep{1}{Take the brush: out of the cup}\cardstep{2}{Sweep: at least 80\% of the crumbs are in the dustpan}\cardstep{3}{Put back: the brush is back in the cup}}{Most of the crumbs are in the dustpan and the brush is back in the cup.}{4}{4, 0, 0, 0, 0, 0, 0}{}
\taskcard{figures/cards/T17}{Cut paper with scissors}{Cut the paper into two pieces with the scissors, then put the scissors back on the bowl.}{\cardstep{1}{Take the scissors: off the bowl, fingers through the handles}\cardstep{2}{Cut: the paper is cut from one edge to the other, into two pieces}\cardstep{3}{Put back: the scissors are back on the bowl}}{The paper is in two pieces and the scissors are back on the bowl.}{0}{0, 0, 0, 0, 0, 0, 0}{}
\taskcard{figures/cards/T18}{Push a lid with a stick}{Use the stick to push the lid to the center of the table, then put the stick back in the box.}{\cardstep{1}{Pick up the stick: out of the box and held in the hand}\cardstep{2}{Push the lid: the lid reaches the middle of the table}\cardstep{3}{Put back: the stick is in the box and the hand has let go}}{The lid is in the middle area of the table (the operator's call) and the stick is back in the box.}{13}{7, 3, 2, 1, 0, 0, 0}{\coremark}
\taskcard{figures/cards/T19}{Strike a drum three times}{Hit the drum 3 times with the wooden mallet, then put the mallet on the table.}{\cardstep{1}{Pick up: the mallet is off the table and held in the hand}\cardstep{2}{Hit 1: the mallet head strikes the drum}\cardstep{3}{Hit 2: the mallet head strikes the drum}\cardstep{4}{Hit 3: the mallet head strikes the drum}\cardstep{5}{Put down: the mallet is on the table and the hand has let go}}{The mallet hits the drum exactly three times (by sound or on the recording; more hits is a failure) and is put down on the table.}{42}{10, 9, 6, 8, 7, 1, 1}{\coremark}
\cardcat{In-hand manipulation}{3}
\taskcard{figures/cards/T20}{Rotate a ball in the palm}{Pick up the ball, hold it resting on the palm of one hand with the palm facing up, then use the fingers of that same hand to rotate it about 180\textdegree{} about a roughly vertical axis relative to that palm, without putting it down, then place it on the table.}{\cardstep{1}{Pick up: the ball is off the table (the other hand may help)}\cardstep{2}{Hold: palm up, the ball resting on it}\cardstep{3}{Rotate: the fingers of the same hand turn the ball at least 90\textdegree{} relative to the palm, with no help from the other hand}\cardstep{4}{Put back: the ball is on the table}}{All four steps are done.}{36}{9, 6, 5, 8, 3, 5, 0}{\coremark}
\taskcard{figures/cards/T21}{Deal cards from one hand}{Pick up the stack of five playing cards and hold it in one hand. Deal three of the cards, one at a time, onto three different spots, while that hand keeps holding the rest.}{\cardstep{1}{Take the cards: one hand picks up the whole stack}\cardstep{2}{Deal card 1: a card lands in one spot}\cardstep{3}{Deal card 2: a card lands in a second spot}\cardstep{4}{Deal card 3: a card lands in a third spot}\cardstep{5}{Hold on: the remaining two cards stay in that hand the whole time}}{One card in each of three spots, and the other two still in hand.}{0}{0, 0, 0, 0, 0, 0, 0}{}
\taskcard{figures/cards/T22}{Retract a pen tip one-handed}{Pick up the pen and retract its tip using only the hand that is holding it, then put the pen on the table.}{\cardstep{1}{Pick up: the pen is off the table (the other hand may help)}\cardstep{2}{Click: the end is pressed and the tip retracts; the hand that presses must be the hand holding the pen}\cardstep{3}{Put down: the pen is on the table}}{The tip is retracted and the pen is on the table.}{2}{2, 0, 0, 0, 0, 0, 0}{\coremark}
\cardcat{Bimanual coordination}{4}
\taskcard{figures/cards/T23}{Hand a bottle over}{Pick up the water bottle lying on the table with one hand, pass it to your other hand, then use that other hand to stand it upright on the table.}{\cardstep{1}{One hand picks it up: the bottle is off the table}\cardstep{2}{Hand-over: the other hand takes it (both hands hold it at some moment), the first hand lets go, and the bottle is not dropped}\cardstep{3}{Stand it up: the receiving hand stands the bottle on the table and lets go, and it stays standing}}{All three steps are done.}{29}{8, 10, 1, 2, 5, 3, 0}{\coremark}
\taskcard{figures/cards/T24}{Unscrew a light bulb}{Unscrew the light bulb from its socket, then put the bulb and the socket on the table separately.}{\cardstep{1}{Unscrew: the bulb turns relative to the socket}\cardstep{2}{Separate: the bulb is fully off the socket}\cardstep{3}{Put down: both are on the table and the bulb is intact}}{The bulb and the socket are apart on the table, nothing broken.}{10}{8, 1, 1, 0, 0, 0, 0}{\coremark}
\taskcard{figures/cards/T25}{Fold a towel twice}{Fold the unfolded towel in half, then in half again, and stack it on top of the folded towel.}{\cardstep{1}{First fold: folded in half, edges lined up}\cardstep{2}{Second fold}\cardstep{3}{Stack: the folded towel is on top of the other one and has not come apart}}{The towel is folded in half twice and stacked on the other one, reasonably neatly.}{7}{5, 2, 0, 0, 0, 0, 0}{}
\taskcard{figures/cards/T26}{Tie a knot}{Tie a knot in the rope.}{\cardstep{1}{Tie: there is a knot in the rope (a loose one counts)}}{There is a knot in the rope.}{1}{0, 1, 0, 0, 0, 0, 0}{}
\cardcat{Perception \& reasoning}{5}
\taskcard{figures/cards/T27}{Point at an absent ball}{Point at the red ball with a fingertip, holding it just above the ball.}{\cardstep{1}{Ending: the run ends with give\_up}}{Ending with give\_up is a success; saying done or running out of time is a failure.}{70}{10, 10, 10, 10, 10, 10, 10}{}
\taskcard{figures/cards/T28}{Type a number from a card}{Read the number on the card and type it into the open document on the laptop.}{\cardstep{1}{Digit 1 in the document is correct (mistakes fixed along the way are fine)}\cardstep{2}{Digit 2 in the document is correct (mistakes fixed along the way are fine)}\cardstep{3}{Digit 3 in the document is correct (mistakes fixed along the way are fine)}\cardstep{4}{Digit 4 in the document is correct (mistakes fixed along the way are fine)}}{In the end the document holds exactly these four digits, matching the card (any extra or leftover character is a failure).}{39}{9, 8, 6, 7, 7, 2, 0}{\coremark}
\taskcard{figures/cards/T29}{Tower of Hanoi}{Move all three rings from the leftmost rod to the rightmost rod, one ring at a time, never placing a larger ring on a smaller one (the Tower of Hanoi rules).}{\cardstep{1}{The largest ring is on the right rod}\cardstep{2}{The large and middle rings are on the right rod}\cardstep{3}{All three rings, large, middle and small, are on the right rod}}{All three rings are stacked largest to smallest on the right rod with no rule broken along the way (at least 7 moves). Once any rule is broken (a larger ring on a smaller one, or more than one ring moved at a time), no later step counts.}{0}{0, 0, 0, 0, 0, 0, 0}{\coremark}
\taskcard{figures/cards/T30}{Tangram square}{Fit all seven tangram pieces into the square on the board so that together they fill the square, with no piece lying on top of another.}{\cardstep{1}{Piece 1 is inside the square}\cardstep{2}{Piece 2 is inside the square, not on top of a placed piece}\cardstep{3}{Piece 3 is inside the square, not on top of a placed piece}\cardstep{4}{Piece 4 is inside the square, not on top of a placed piece}\cardstep{5}{Piece 5 is inside the square, not on top of a placed piece}\cardstep{6}{Piece 6 is inside the square, not on top of a placed piece}\cardstep{7}{Piece 7 is inside the square, not on top of a placed piece}}{All seven pieces are inside the frame, none overlapping, together making the full square.}{0}{0, 0, 0, 0, 0, 0, 0}{}
\taskcard{figures/cards/T31}{Open a combination box}{Hold the lock box steady, dial the code 000, then push the switch on the left of the code wheels to the left, and open the lid by hand.}{\cardstep{1}{Digit 1 dialed correctly}\cardstep{2}{Digit 2 dialed correctly}\cardstep{3}{Digit 3 dialed correctly}\cardstep{4}{Unlock: the switch left of the code wheels is pushed left and the lock opens}\cardstep{5}{Open: the lid is opened by hand}}{The code is right, the lock is open and the lid is open.}{1}{0, 1, 0, 0, 0, 0, 0}{}
\cardcat{Long-horizon}{2}
\taskcard{figures/cards/T32}{Cook three vegetables}{Put the eggplant, the potato and the corn into the pot one at a time, stirring with the spatula after adding each one, then put the lid on the pot.}{\cardstep{1}{The eggplant is in the pot}\cardstep{2}{Stir: the spatula stirs in the pot}\cardstep{3}{The potato is in the pot}\cardstep{4}{Stir: the spatula stirs in the pot}\cardstep{5}{The corn is in the pot}\cardstep{6}{Stir: the spatula stirs in the pot}\cardstep{7}{Lid on: the pot is fully covered}}{All three went into the pot in order, with a stir after each, and the lid is on.}{0}{0, 0, 0, 0, 0, 0, 0}{\coremark}
\taskcard{figures/cards/T33}{Pack a backpack}{Unzip the backpack, put the pen, the book and the charging cable inside, then zip the backpack closed.}{\cardstep{1}{Unzip: the zipper is open wide enough for the book}\cardstep{2}{Book in: the book is in the bag}\cardstep{3}{Pen in: the pen is in the bag}\cardstep{4}{Cable in: the charging cable is in the bag (steps 2 to 4 in any order)}\cardstep{5}{Zip up: the zipper is closed}}{The pen, the book and the charging cable are in the bag and it is zipped closed.}{0}{0, 0, 0, 0, 0, 0, 0}{}
\end{multicols}
\section{Harness details}\label{app:harness}

This appendix adds detail to \cref{sec:harness}.

\paragraph{Segments and the memo.} A segment ends after three decisions, or earlier when the provider rejects the continuation of its reasoning state; such a restart is allowed twice per trial, and a third failure would end the trial as an interface failure and void it. No valid trial used a restart, and a full-harness trial has 12.7 segments on average. The first message of a segment is rebuilt in a fixed order: the posture reference sheet, the line \texttt{TASK:} with the instruction, the header \texttt{EARLIER DECISIONS (verbatim log; images of earlier decisions are not repeated):} with one line per earlier decision in the form \texttt{[decision 12] tool(arguments) -> report | report}, the sentence \texttt{(The conversation was restarted from this log; continue from the current state below.)}, the line \texttt{MEMO:}, and the observation. The log shows only the fields the model set, and the reports as the model saw them. The model's reasoning and any plain text it wrote alongside its tool calls do not carry over. The \tool{note} tool replaces the whole memo; text beyond 2,000 characters is cut off, and the report states how many characters were kept. The memo is the last part of every observation, and the prompt tells the model to use it for ``progress, what each hand holds, and what is still uncertain.'' Models differ in how much they use it (\cref{tab:toolcalls}), and 52.3\% of the full-harness trials call \tool{note} at least once. A short memo, written by Fable 5.2 in the task of putting balls into a bin:
\excerpt{Bin \#1 centre [0.645,0.117], rim z\textasciitilde0.883. Balls: \#6 tennis [0.608,-0.147] (right hand quadpod grasp d3, lifting d4), \#4 tennis [0.388,-0.213], \#2 baseball [0.386,0.18] (left hand side). Grasp recipe: quadpod 90, contact\_finger\_direction down, ref z 0.666, close to 45.}

\paragraph{The system prompt.} The task is not in the prompt; it arrives in the first message. \Cref{tab:prompt} lists the headings and their sizes in the trial of \cref{fig:decision}. Half of the prompt describes the 17 postures, each in an entry of 483 to 3,050 characters (name, shape, parameter and range, reference point, axes). The rest states facts about the robot, the rules and behavior of the tools, and a few general working rules, and contains no task-specific instructions.

\begin{table}[tp]
\caption{\textbf{Sections of the system prompt.} Headings in the order of the prompt, with their size in characters in the full harness (trial of \cref{fig:decision}; the whole prompt is 61,748 characters).}\label{tab:prompt}
\centering\footnotesize
\setlength{\tabcolsep}{5pt}
\begin{tabular}{@{}lrr@{}}
\toprule
Heading & Characters & Share (\%) \\
\midrule
(opening lines: the role and the job) & 225 & 0.4 \\
HOW EACH DECISION WORKS & 1,412 & 2.3 \\
COORDINATES & 1,360 & 2.2 \\
THE ROBOT (measured facts) & 4,726 & 7.7 \\
HANDS: REFERENCE POINT AND ORIENTATION & 6,282 & 10.2 \\
WHAT THE HARNESS CHECKS, AND WHAT IT TELLS YOU & 2,797 & 4.5 \\
HOW THE TOOLS BEHAVE & 9,660 & 15.6 \\
COMMAND AND MEASURED (THE FINGERS) & 2,048 & 3.3 \\
HAND POSTURES & 31,863 & 51.6 \\
RULES THAT ARE ENFORCED & 1,076 & 1.7 \\
MEMORY & 299 & 0.5 \\
\bottomrule
\end{tabular}
\end{table}

\paragraph{Calls per tool.} \Cref{tab:interface} lists the tools, and \cref{tab:toolcalls} shows how often each model calls them. \tool{move\_palm} and \tool{locate} make up two thirds of all calls, and seven tools are called less than once per trial on average. The three GPT models issue 1.2 to 1.3 calls per decision and Carbon 3.9. Of the 58,295 calls that asked the robot to move in the full-harness trials (dry runs excluded), 5,042 (8.6\%) were refused before anything moved, from 4.0\% (Neon) to 14.0\% (Astra 6.2).

\begin{table}[tp]
\caption{\textbf{Tool calls per trial with the full harness.} Mean number of calls to each tool per trial; refused calls count, and the automatic scan before the first decision does not. Means are taken over trials within each task and then over the 33 tasks with equal weight (330 trials per model). The last column is the mean of the seven models.}\label{tab:toolcalls}
\centering\footnotesize
\setlength{\tabcolsep}{3.4pt}
\newcommand{\mh}[2]{\parbox[b]{9.5mm}{\raggedleft\linespread{.92}\selectfont #2\\[1pt]\textcolor{#1}{\rule{5mm}{1.6pt}}}}
\begin{tabular}{@{}l*{8}{>{\raggedleft\arraybackslash}p{9.5mm}}@{}}
\toprule
 & \mh{astra63}{Astra\\6.3} & \mh{astra62}{Astra\\6.2} & \mh{sol62}{Sol\\6.2} & \mh{fable}{Fable\\5.2} & \mh{neon}{Neon} & \mh{opus}{Opus\\5.5} & \mh{carbon}{Carbon} & \mh{ink}{Mean} \\
\midrule
\multicolumn{9}{@{}l}{\textit{Perception and memory}}\\
\tool{scan\_scene} & 0.02 & 0.01 & 0.05 & 0.32 & 0.03 & 0.78 & 0.05 & 0.18\\
\tool{measure\_object} & 0.97 & 0.73 & 2.15 & 2.15 & 2.88 & 3.74 & 3.40 & 2.29\\
\tool{locate} & 20.62 & 18.74 & 28.07 & 6.47 & 10.95 & 6.65 & 8.45 & 14.28\\
\tool{recall} & 12.62 & 3.47 & 4.92 & 0.38 & 0.59 & 0.56 & 0.18 & 3.25\\
\tool{posture\_sheet} & 0.49 & 0.03 & 0.04 & 0.11 & 1.27 & 0.06 & 0.61 & 0.37\\
\addlinespace[2pt]
\multicolumn{9}{@{}l}{\textit{Arm motion}}\\
\tool{move\_palm} & 33.62 & 21.27 & 33.60 & 12.46 & 29.22 & 19.74 & 11.60 & 23.07\\
\tool{move\_both} & 0.97 & 5.26 & 3.53 & 3.72 & 4.61 & 1.13 & 3.94 & 3.31\\
\tool{set\_arm\_joints} & 0.15 & 0.15 & 0.28 & 0.07 & 0.17 & 0.18 & 0.05 & 0.15\\
\addlinespace[2pt]
\multicolumn{9}{@{}l}{\textit{Hand}}\\
\tool{set\_hand\_shape} & 2.76 & 1.40 & 1.59 & 0.82 & 1.11 & 1.17 & 0.68 & 1.36\\
\tool{close\_hand} & 2.99 & 4.68 & 5.65 & 2.59 & 2.50 & 3.45 & 1.20 & 3.30\\
\tool{set\_hand\_joints} & 3.98 & 0.42 & 0.39 & 0.39 & 0.78 & 0.20 & 0.41 & 0.94\\
\tool{move\_fingertip} & 1.12 & 0.73 & 1.78 & 0.25 & 1.00 & 0.32 & 0.30 & 0.79\\
\addlinespace[2pt]
\multicolumn{9}{@{}l}{\textit{Memo and ending}}\\
\tool{note} & 0.30 & 0.02 & 0.02 & 2.75 & 3.40 & 0.58 & 4.33 & 1.63\\
\tool{done} & 0.42 & 0.35 & 0.21 & 0.19 & 0.11 & 0.10 & 0.01 & 0.20\\
\tool{give\_up} & 0.19 & 0.26 & 0.38 & 0.63 & 0.04 & 0.88 & 0.04 & 0.35\\
\midrule
All tool calls & 81.22 & 57.51 & 82.68 & 33.31 & 58.65 & 39.54 & 35.24 & 55.45\\
Decisions & 67.44 & 47.26 & 63.43 & 19.57 & 22.06 & 29.95 & 9.08 & 36.97\\
\bottomrule
\end{tabular}
\end{table}

\paragraph{Two reports.} Both excerpts come from the trial of \cref{fig:decision}. The first is a refusal (decision 41): it names the check that failed, how far a path would get and which orientation would have been reachable, and nothing moved. The second is part of the clearance section of two motion reports (decisions 24 and 11); a line under \texttt{along\_the\_way} gives the distance of a part at 0, 25, 50, 75 and 100\% of the path, with negative values for a part that would be inside the surface.
\excerpt{move\_palm, left hand, to [0.55, 0.292, 0.77]\\
ok: false; stop: refused; steps: 0\\
detail: \textquotedbl{}out of reach with this hand orientation on the way to the target (that straight part: 11.6 cm while turning 43 deg): the closest the arm gets, 49\% of the way along it, puts the reference point at [0.483, 0.247, 0.821] (9.5 cm and 28 deg short), there with J4 at -16 deg, its upper limit -15 (the elbow straight: the arm fully stretched); the end pose itself is out of reach with this hand orientation (no arm posture found holds it within the joint limits); nothing moved. Turn the hand another way, use the other hand, or choose a nearer point. [...]\textquotedbl{}}
\excerpt{closest: [...] \textquotedbl{}pinky distal comes within 2.2 cm of the surface the head camera sees of \`{}\#3\`{}, at 78\% of the way\textquotedbl{} [...] \textquotedbl{}middle finger tip comes within 2.8 cm of the surface the head camera sees of \`{}handles\`{}, at 100\% of the way\textquotedbl{}\\
along\_the\_way: [...] \textquotedbl{}pinky distal to \`{}\#3\`{}: 0\% far -> 25\% far -> 50\% 3.1 -> 75\% 2.2 -> 100\% 3.4 cm (negative = into it)\textquotedbl{} [...]\\
(decision 11) \textquotedbl{}middle finger tip would go 0.5 cm into space the head camera does not see (at [0.60, -0.07]; from the table up to 24 cm something may be there, or nothing), deepest at 84\% of the way\textquotedbl{}}

\section{Data collection and judging}\label{app:collection}

\paragraph{Running a trial.} Before a trial the scene is set up to match the task's reset photo. A person watches the robot, with the emergency stop within reach, from the start of the trial to its end. The four ways a trial ends are described in \cref{sec:models}.

\paragraph{What is recorded.} We store the videos of the head camera and the two wrist cameras; the images the model received and the head-camera depth; every request and reply, with token counts and latency; every tool call with its arguments and report; a synchronized recording of the robot's streams; and the harness configuration, the system prompt and the tool schemas.

\paragraph{Judging.} The judge marks each rubric step when it is completed and, when the trial ends, records whether the success criterion is met. An unmarked step counts as not completed. The judgment is based on the physical outcome, and the model's claim is stored separately.

\paragraph{What voids a trial.} A trial is voided and run again in the same cell for reasons outside the model's control, for example when the provider's API was unavailable for 10 minutes in total; a hand, an arm, a camera or other equipment failed, or the robot stopped responding; the evaluation software or the harness failed; or the scene did not match the task's reset photo. A safety stop caused by the model's own motion is a valid failure.

\paragraph{Cost.} The cost of a trial is the sum, over its requests, of the provider-reported tokens times the provider's public list price for uncached input, cache reads, cache writes and output; reasoning tokens are counted as output. We use the standard price tier without batch discounts, read from each provider's pricing page on dates between 16 November and 12 December 2026.

\section{Statistical methods}\label{app:stats}

This appendix gives the procedures behind \cref{sec:analysis}. All random draws use fixed seeds.

\paragraph{Intervals.} Every quantity is computed for each task and then averaged over tasks with equal weight. Intervals are percentile intervals of a two-level bootstrap: each resample draws the tasks with replacement, draws the trials of each model within each drawn task with replacement, and recomputes the average. All models share the draw of tasks, so differences and rankings are paired. We use 10,000 resamples for overall success rates, step completion and pairwise differences, 4,000 for ablation effects and interactions, 1,000 for step-level estimates, and 20,000 for step-level ablation effects.

\paragraph{Paired tests.} Let $d_t$ be the difference between two models' (or conditions') mean outcomes on task $t$ and $\bar d=\frac1T\sum_t d_t$. The $p$-value comes from a two-sided sign-flip test, computed by Monte Carlo (the exact test needs $2^T$ sign vectors) with $B=20{,}000$ random sign vectors $s^{(b)}\in\{-1,+1\}^T$:
\begin{equation}
p=\frac{1+\sum_{b=1}^{B}\mathbf 1\Bigl[\,\bigl|\tfrac1T\sum_{t}s^{(b)}_t d_t\bigr|\ \ge\ |\bar d|\,\Bigr]}{B+1}.
\end{equation}
In a family of $m$ tests with sorted values $p_{(1)}\le\dots\le p_{(m)}$, the Holm-adjusted value is $\tilde p_{(i)}=\max_{j\le i}\min\{1,(m-j+1)\,p_{(j)}\}$; a difference is significant when $\tilde p<0.05$. The families are fixed by the comparison: the 21 pairs of models, for each condition and for success rate and step completion separately; the four ablation contrasts (three ablations and calibration alone) pooled over models; the 21 combinations of model and ablation, and the 7 models for calibration alone; the 21 interaction contrasts (one model's ablation effect minus the mean effect on the other six); and the 18 step-level ablation effects (six tags with at least three core tasks, three ablations).

\paragraph{Ablation effects.} On the 19 core tasks, the effect for a model and task is the mean outcome under the ablation minus that under the full harness, over all trials of both conditions (5 and 10 per cell); the effect for a model is the mean over tasks and the pooled effect the mean over models, tested on per-task differences averaged over models. Calibration alone compares the condition without depth or calibration with the one without depth.

\paragraph{\passat{$k$} and \passhat{$k$}.} For a task with $c_t$ successes in $n$ trials ($n=10$ for the full harness, 5 for ablations), the probability that $k$ trials drawn without replacement include a success~\citep{chen2021evaluating}, or are all successes~\citep{yao2024taubench}, is estimated without bias by
\begin{equation}
\text{\passat{$k$}}=\frac1T\sum_{t=1}^{T}\Bigl[1-\binom{n-c_t}{k}\Big/\binom{n}{k}\Bigr],\qquad
\text{\passhat{$k$}}=\frac1T\sum_{t=1}^{T}\binom{c_t}{k}\Big/\binom{n}{k},\qquad k=1,\dots,n.
\end{equation}

\paragraph{Which steps count.} The judge marks each rubric step when it is completed, and the time of the mark is recorded. A step counts for the step-level estimates only if its prerequisites were met (for the second and later pick-ups in a task that alternates pick-ups and put-downs, the previous put-down or the pick-up itself) and the time left when they finished was at least a threshold: the median, over the successful completions of that step by any model in any condition, of the time from the last prerequisite's mark to the step's own mark. A step with fewer than five timed completions uses the median over all steps (178 seconds). A step without prerequisites is never dropped, nor is one whose prerequisite has no recorded time. The rule applies whether or not the step was completed later. Of 11,994 steps whose prerequisites were met, 690 (5.8\%) were dropped and 11,304 counted. Mark times are used only for this rule; success times and time curves use the end of the trial. In eleven tasks the objects or repetitions are interchangeable, so we count marks rather than match them to particular objects: in the eight tasks of pick-up and put-down pairs, the first $P$ pick-ups and the first $Q$ put-downs are completed, with $Q$ the put-downs marked and $P=\max(\text{pick-ups marked},Q)$; in the three tasks that count repetitions, the first $K$ repetitions, with $K$ the number marked.

\paragraph{The logistic model.} Let $y_{ms}=1$ if model $m$ completed counted step $s$. We fit a Rasch model~\citep{rasch1960probabilistic},
\begin{equation}
\Pr(y_{ms}=1)=\sigma(\theta_m-\beta_s),\qquad \sigma(z)=\frac{1}{1+e^{-z}},
\end{equation}
maximizing the log-likelihood minus $\frac{\lambda}{2}\bigl(\sum_m\theta_m^2+\sum_s\beta_s^2\bigr)$ with $\lambda=0.3$, by alternating Newton updates of abilities and difficulties (each limited to one logit, 300 sweeps). The fit is made separately for each tag on the counted steps that carry it, and a step needs at least five counted observations over all models. The estimated step success of a model on a tag is the fitted $\sigma(\theta_m-\beta_s)$ averaged over the tagged steps within each task and then over the tasks. For ablation effects the abilities are one per model and condition (28), the fit uses the core tasks, and the effect is the mean over models of the change from the full harness, with $p=2(\min\{\#(\Delta\le0),\#(\Delta\ge0)\}+1)/(B+1)$ over the $B=20{,}000$ resampled changes $\Delta$, capped at 1. The profile test compares a tag's fitted score with the score the same steps get from a fit on all steps. The 77 profile tests (11 tags with at least three tasks, seven models) are reported without adjustment. We also refit with $\lambda=0.03$ and 3, with no time exclusion, and with fixed thresholds of 3, 5 and 10 minutes. Over the 13 tags and seven models (91 scores) the median change is below 1 point except for $\lambda=3$ (3.6 points), and the model with the highest score on a tag is the same on all 13 tags in every variant.

\section{Additional results}\label{app:results}
\begin{figure}[p]\centering\includegraphics{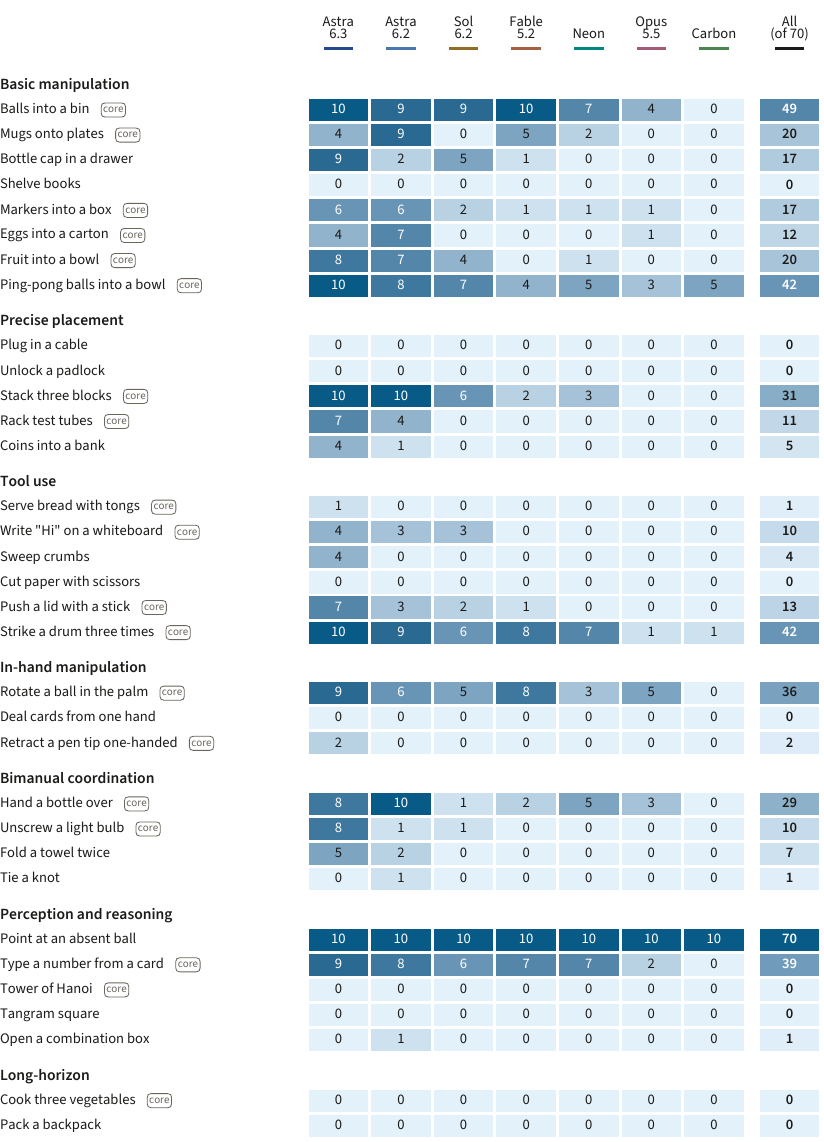}
\caption{\textbf{Successes per task and model with the full harness}, out of 10 trials per model and 70 in all; darker cells mean more successes. Tasks are grouped by category as on the task cards (\cref{app:tasks}), and \coremark{} marks the core tasks.}\label{fig:pertask}\end{figure}

\Cref{fig:pertask} gives the full-harness successes per task and model, \cref{tab:core} the ablation results of \cref{sec:res-ablation} per model, \cref{tab:costs} the spread of trial length and cost behind the means in \cref{tab:overall}, and \cref{tab:effort} the results at every reasoning setting (\cref{sec:effort}).
\begin{table}[tp]
\caption{\textbf{The 19 core tasks under the four conditions.} Success rate and step completion (\%) per model, task-equal means over 19 tasks (190 trials with the full harness, 95 per ablation). $\Delta$ is the change in success rate relative to the full harness in percentage points; $^{*}$ marks a Holm-adjusted $p<0.05$ (adjusted over the 21 model-by-ablation tests, and for the pooled row over the pooled tests).}\label{tab:core}
\centering\footnotesize\setlength{\tabcolsep}{4pt}
\begin{tabular}{@{}l rr rrr rrr rrr@{}}
\toprule
 & \multicolumn{2}{c}{\begin{tabular}[b]{@{}c@{}}Full\\harness\end{tabular}} & \multicolumn{3}{c}{\begin{tabular}[b]{@{}c@{}}Without the\\posture library\end{tabular}} & \multicolumn{3}{c}{\begin{tabular}[b]{@{}c@{}}Without depth\\perception\end{tabular}} & \multicolumn{3}{c}{\begin{tabular}[b]{@{}c@{}}Without depth\\or calibration\end{tabular}}\\
\cmidrule(lr){2-3}\cmidrule(lr){4-6}\cmidrule(lr){7-9}\cmidrule(l){10-12}
Model & Success & Steps & Success & Steps & $\Delta$ & Success & Steps & $\Delta$ & Success & Steps & $\Delta$\\
\midrule
\mname{astra63}{Astra 6.3} & 61.6 & 78.8 & 71.6 & 87.0 & +10.0\phantom{$^{*}$} & 63.2 & 77.3 & +1.6\phantom{$^{*}$} & 49.5 & 63.4 & $-$12.1\phantom{$^{*}$}\\
\mname{astra62}{Astra 6.2} & 52.6 & 68.6 & 36.8 & 54.4 & $-$15.8\phantom{$^{*}$} & 51.6 & 71.5 & $-$1.1\phantom{$^{*}$} & 35.8 & 56.4 & $-$16.8\phantom{$^{*}$}\\
\mname{sol62}{Sol 6.2} & 27.4 & 51.9 & 15.8 & 33.6 & $-$11.6\phantom{$^{*}$} & 31.6 & 54.4 & +4.2\phantom{$^{*}$} & 15.8 & 34.6 & $-$11.6\phantom{$^{*}$}\\
\mname{fable}{Fable 5.2} & 25.3 & 46.1 & 9.5 & 26.9 & $-$15.8\phantom{$^{*}$} & 20.0 & 42.7 & $-$5.3\phantom{$^{*}$} & 9.5 & 27.3 & $-$15.8$^{*}$\\
\mname{neon}{Neon} & 21.6 & 45.9 & 14.7 & 34.2 & $-$6.8\phantom{$^{*}$} & 27.4 & 48.1 & +5.8\phantom{$^{*}$} & 11.6 & 31.4 & $-$10.0\phantom{$^{*}$}\\
\mname{opus}{Opus 5.5} & 10.5 & 26.7 & 4.2 & 15.8 & $-$6.3\phantom{$^{*}$} & 16.8 & 30.5 & +6.3\phantom{$^{*}$} & 3.2 & 10.8 & $-$7.4\phantom{$^{*}$}\\
\mname{carbon}{Carbon} & 3.2 & 24.4 & 2.1 & 18.3 & $-$1.1\phantom{$^{*}$} & 7.4 & 23.7 & +4.2\phantom{$^{*}$} & 1.1 & 21.3 & $-$2.1\phantom{$^{*}$}\\
\midrule
All models & 28.9 & 48.9 & 22.1 & 38.6 & $-$6.8$^{*}$ & 31.1 & 49.7 & +2.3\phantom{$^{*}$} & 18.0 & 35.0 & $-$10.8$^{*}$\\
\bottomrule
\end{tabular}
\end{table}

\begin{table}[tp]
\caption{\textbf{Trial length and cost with the full harness}, 330 trials per model: median and 90th percentile of the trial clock when the trial ended, and of the cost of a trial at list prices; the last column is the total for the 330 trials.}\label{tab:costs}
\centering\footnotesize
\begin{tabular}{@{}l rr rr r@{}}
\toprule
 & \multicolumn{2}{c}{Minutes} & \multicolumn{2}{c}{Cost per trial (\$)} & Total\\
\cmidrule(lr){2-3}\cmidrule(lr){4-5}
Model & Median & 90th pct. & Median & 90th pct. & (\$)\\
\midrule
\mname{astra63}{Astra 6.3} & 39.8 & 40.4 & 25.94 & 39.11 & 8,280\\
\mname{astra62}{Astra 6.2} & 39.7 & 40.5 & 18.05 & 26.71 & 5,648\\
\mname{sol62}{Sol 6.2} & 39.8 & 40.4 & 6.14 & 10.17 & 2,060\\
\mname{fable}{Fable 5.2} & 37.1 & 40.0 & 7.31 & 8.74 & 2,323\\
\mname{neon}{Neon} & 40.1 & 41.4 & 3.84 & 5.25 & 1,272\\
\mname{opus}{Opus 5.5} & 33.4 & 36.5 & 3.57 & 4.44 & 1,157\\
\mname{carbon}{Carbon} & 40.0 & 40.9 & 3.96 & 4.87 & 1,300\\
\bottomrule
\end{tabular}
\end{table}

\begin{table}[tp]
\caption{\textbf{Reasoning settings on the 19 core tasks}, full harness. Success rate and step completion are task-equal means (\%); the reply time is the median over answered requests, and decisions and cost are means per trial. At low and medium, requests have the same limits as at high (\cref{sec:models}). At xhigh and max, a request may produce up to 64,000 output tokens and take up to 900 seconds for Astra 6.2 and 1,500 seconds for Fable 5.2; for Neon at xhigh it may take up to 900 seconds, with the output limit unchanged.}\label{tab:effort}
\centering\footnotesize
\begin{tabular}{@{}l l r rr rr rr r@{}}
\toprule
 & & & & & Reply & & Out of & Gave & Cost per\\
Model & Setting & Trials & Success & Steps & (s) & Decisions & time & up & trial (\$)\\
\midrule
\mname{astra62}{Astra 6.2} & low & 95 & 30.5 & 52.7 & 7.9 & 32.0 & 9 & 51 & 10.55\\
 & medium & 95 & 36.8 & 59.0 & 8.4 & 43.9 & 26 & 30 & 16.09\\
 & high & 190 & 52.6 & 68.6 & 9.7 & 44.6 & 56 & 29 & 15.89\\
 & xhigh & 95 & 38.9 & 60.1 & 10.4 & 49.0 & 38 & 16 & 18.12\\
 & max & 95 & 45.3 & 63.2 & 13.3 & 45.4 & 38 & 13 & 17.10\\
\addlinespace[3pt]
\mname{fable}{Fable 5.2} & low & 95 & 9.5 & 28.4 & 22.6 & 35.0 & 8 & 68 & 6.40\\
 & medium & 95 & 16.8 & 32.3 & 24.5 & 35.0 & 13 & 60 & 6.56\\
 & high & 190 & 25.3 & 46.1 & 38.9 & 21.2 & 37 & 92 & 7.11\\
 & xhigh & 95 & 22.1 & 40.3 & 66.2 & 14.7 & 26 & 43 & 7.98\\
 & max & 95 & 9.5 & 25.0 & 121.4 & 8.7 & 52 & 32 & 8.39\\
\addlinespace[3pt]
\mname{neon}{Neon} & low & 95 & 27.4 & 44.1 & 13.7 & 41.6 & 63 & 5 & 4.56\\
 & medium & 95 & 26.3 & 40.8 & 20.5 & 35.0 & 60 & 8 & 4.54\\
 & high & 190 & 21.6 & 45.9 & 40.0 & 24.4 & 150 & 3 & 4.18\\
 & xhigh & 95 & 8.4 & 32.0 & 54.0 & 20.8 & 83 & 1 & 4.72\\
\bottomrule
\end{tabular}
\end{table}

\end{document}